\documentclass[10pt,twocolumn,letterpaper]{article}

\usepackage[pagenumbers]{cvpr}

\usepackage{multirow}
\usepackage{makecell}
\usepackage{algorithm}
\usepackage{algpseudocode}
\usepackage{xspace}
\usepackage{placeins}
\usepackage{afterpage}

\newcommand{\parlabel}[1]{\par\vspace{3pt plus 1pt minus 1pt}\noindent\textbf{#1}}

\DeclareMathOperator*{\argmax}{arg\,max}

\newcommand{\zs}{\mathrm{zs}}
\newcommand{\Cset}{\mathcal C}
\newcommand{\Sset}{\mathcal S}
\newcommand{\Aset}{\mathcal A}
\newcommand{\Zset}{\mathcal Z}
\newcommand{\Jobj}{\mathcal J}

\newcommand{\yes}{\(\checkmark\)}
\newcommand{\no}{\(\times\)}

\newcommand{\rtr}{RtR\xspace}

\newif\ifarxivversion
\newcommand{\suppmat}{supplementary material}

\newcommand{\suppprefix}{S}
\newcommand{\mainpaper}{the main paper}
\newcommand{\ofmainpaper}{ of the main paper}
\newcommand{\thisdoc}{this document}

\definecolor{cvprblue}{rgb}{0.21,0.49,0.74}
\usepackage[pagebackref,breaklinks,colorlinks,allcolors=cvprblue]{hyperref}

\arxivversiontrue
\renewcommand{\suppmat}{appendix}

\renewcommand{\suppprefix}{A}
\renewcommand{\mainpaper}{the main text}
\renewcommand{\ofmainpaper}{}
\renewcommand{\thisdoc}{this appendix}

\def\confName{CVPR}
\def\confYear{2027}

\title{Route-then-Refine: Decoupling Routing from Adaptation for Few-Shot Continual Learning of Vision-Language Models}

\author{Sungho Jeon \qquad Myeongjae Jeon\\
POSTECH\\
{\tt\small \{sunghojeon,mj.jeon\}@postech.ac.kr}
}

\begin{document}
\maketitle
\begin{abstract}
Pre-trained vision-language models (VLMs), such as CLIP, can recognize classes from their names alone, but adapting them after deployment relies on labeled data that arrives sequentially and in small amounts.
Few-shot continual learning (CL) of VLMs adapts the model to a sequence of tasks with a few labeled examples per class, while retaining what it already knows.
When each task is learned in a separate module, prediction involves two roles: \emph{routing}, which selects the appropriate module for an input, and \emph{recognition}, which separates the classes within it.
We find that adapting the visual representation improved recognition, while the frozen representation routed as accurately as the adapted one.
Within a task, the gain from an adapted representation depended on the classifier paired with it, and refitting the classifier to that representation improved recognition with the same visual adapter.
Therefore, routing can rely on the frozen representation, and recognition can pair an adapted representation with a classifier refitted to it.
Based on these observations, we propose Route-then-Refine (\rtr), a few-shot CL method that decouples routing from adaptation.
\rtr routes each input in a shared frozen space with a selection criterion refitted as tasks arrive, and refines recognition in a task-specific space by adapting the representation and refitting the classifier to it.
On X-TAIL and MTIL, \rtr achieves state-of-the-art final accuracy across all shot settings.
\rtr also adapts with low GPU memory usage, nearly unchanged from 1 to 16 shots, on a commodity GPU and a real-world edge device, and it is the only profiled method that completes every setting on the edge device.
\end{abstract}

\section{Introduction}
\label{sec:intro}

A recognition system is trained on data collected before deployment, but its inputs later shift in domain and in the classes of interest, which calls for continual adaptation to a changing environment.
In practice, labeling many examples for every change is rarely affordable.
Instead, labeled examples arrive sequentially, grouped by domain and a few at a time.
Adaptation must therefore proceed from a few labels per class without losing what was learned earlier~\cite{french1999}.

Pre-trained vision-language models (VLMs) such as CLIP~\cite{clip} offer a strong starting point.
They provide a classifier for any class from its name, and a new task thus starts with a zero-shot classifier before any task-specific training.
Zero-shot accuracy, however, varies across domains and often falls short of what a target domain requires, so adaptation is still needed.
Few-shot continual learning (CL) of VLMs~\cite{rail,lada} studies this problem, which also requires preserving pre-trained knowledge.

Since the few labels of a task cannot support learning a representation from scratch, adaptation must build on the pre-trained representation, and a central design question has been which part of it to update and how far.
Too little leaves the domain gap in place, and too much overfits the few examples and loses pre-trained knowledge.
Existing methods in general CL and in CL of VLMs therefore update different parts of the model, from classifiers on frozen features~\cite{rail} to prompts or adapters on a frozen image encoder~\cite{sprompts,hideprompt,lada} and parameter masks or expert modules inside the network~\cite{packnet,hat,supsup,moeadapters}.
Many of them keep what is learned for a task in a module of its own and share the backbone across tasks.
We refer to them as \emph{modular} CL methods.
In a modular CL method, prediction involves two roles~\cite{kim2022theoretical}: \emph{routing}, which selects the task appropriate for an input, and \emph{recognition}, which separates the classes within the selected task.
The two roles separate different entities, tasks in one case and the classes within a task in the other, so a representation adapted from a few examples need not serve both equally well.
The question is then not only what to update but which role the update serves.

Modular methods separate the two roles by design.
The task is typically selected from frozen features by matching stored prototypes, by a learned task classifier, or by task-wise detectors~\cite{sprompts,hideprompt,moeadapters}, while adaptation serves recognition.
Within this structure, we study which representation each role should use and how its decision rule should be learned from a few labeled examples.
The first question is whether a representation adapted for recognition yields a comparable gain in task selection.
The second is how the recognition gain of an adapted representation depends on the classifier paired with it, since CLIP predicts from visual features and text prototypes jointly.

Our empirical analysis (\cref{sec:analysis}) yields two findings.
First, the shared frozen representation already routed accurately, and a representation that improved recognition did not improve routing further.
Second, with the same visual adapter, refitting the classifier in the adapted space improved recognition, and the gain from adaptation was larger with the refitted classifier than with the unchanged one.
The benefit of an adapted representation thus depended on the role it served and on the classifier paired with it.
In our design, routing keeps the shared frozen representation and updates only its selection criterion, whereas recognition, when it adapts the representation, refits the classifier in that space.
We refer to this division as decoupling routing from adaptation, since the selection criterion is updated independently of how the visual representation is adapted.

We propose Route-then-Refine (\rtr) based on this decoupling.
When a task arrives, \rtr adapts the text prototypes of its class names to the training examples and learns two decision rules from the adapted prototypes, one for selection and one for recognition.
For selection, the routing refit shifts the prototypes of all arrived classes within the shared frozen space, using the stored frozen features of past tasks and those of the new task.
For recognition, \rtr trains a visual adapter for the task and refits the classifier in the adapted space, and the adapter and classifier are stored as a pair and frozen.
The selection criterion is thus refitted over all arrived classes whenever a new task is learned, whereas the recognition function of each past task is preserved.
At inference, routing in the frozen space selects the task whose adapted visual path is used for recognition, while the classes of tasks that have not arrived keep their zero-shot prototypes and remain candidates.

Experiments on the few-shot settings of X-TAIL and MTIL show that \rtr achieves state-of-the-art final accuracy.
Beyond accuracy, we evaluate \rtr for real-world deployment, where memory constrains the devices on which adaptation can run.
On a commodity GPU (RTX 3090) and an edge device (Jetson Orin NX), \rtr adapts with the lowest GPU memory usage among the profiled methods, nearly unchanged from 1 to 16 shots, and completes every setting on both.
Our contributions are as follows:
\begin{itemize}[leftmargin=*,itemsep=1pt,topsep=2pt]
\item We present an empirical analysis that separates the effect of representation adaptation on task selection from its effect on recognition in few-shot CL of VLMs. It shows that the frozen representation routes as accurately as one adapted for recognition and that the gain of an adapted representation depends on the classifier paired with it.
\item We propose Route-then-Refine (\rtr), which learns two decision rules from text prototypes: a routing refit that updates the selection criterion over all arrived classes in the shared frozen space whenever a task arrives, and a classifier refit in the adapted space of each task, whose result is preserved together with the adapter.
\item On X-TAIL and MTIL, \rtr achieves state-of-the-art final accuracy across all few-shot settings, and ablations and further evaluations support the design. Its low GPU memory usage allows adaptation on a commodity GPU and an edge device, and it is the only profiled method that completes every setting on the edge device.
\end{itemize}

\section{Related Work}
\label{sec:related}

\parlabel{Few-shot continual learning.}
Few-shot class-incremental learning (FSCIL) learns new classes from a few examples after a base session that trains the backbone on a large set of base classes~\cite{fscil}.
CEC~\cite{cec} decouples representation learning from classifier updates and evolves the classifiers of all sessions with a graph model, and FACT~\cite{fact} reserves embedding space for future classes with virtual prototypes.
The X-TAIL and MTIL benchmarks~\cite{rail,zscl} that we adopt differ from FSCIL in that adaptation starts from a pre-trained VLM, the tasks come from different domains, and no base session provides a large labeled set of downstream classes in advance.

\parlabel{Continual learning of vision-language models.}
CL of VLMs must adapt to new tasks while preserving both the accuracy on earlier tasks and the zero-shot ability obtained from pre-training.
Zero-shot CLIP is itself a strong baseline~\cite{thengane2022}, and methods that adapt it differ in how they update the model and preserve its knowledge.
ZSCL~\cite{zscl} updates the shared model and limits its change by distillation~\cite{hinton2015} on reference data and by weight averaging during training.
RAIL~\cite{rail} keeps the encoders fixed and learns the classifier analytically on frozen features, in primal and dual (kernel) forms, and fuses the result with the zero-shot prediction.
MoE-Adapters~\cite{moeadapters} and DAC~\cite{dac} organize the added capacity into experts. The former combines experts through task-specific routers and chooses between the adapted and zero-shot paths with a distribution discriminative auto-selector, and the latter decomposes a LoRA module into a rank-1 expert pool with selective, orthogonality-regularized updates.

\parlabel{Selecting and using task-specific knowledge.}
Modules dedicated to single tasks reduce interference but must be selected at inference, and the selection then shapes the final prediction.
LADA~\cite{lada} avoids this selection by placing label-specific memory units after the frozen image encoder in one expandable representation.
S-Prompts~\cite{sprompts} learns domain-specific prompts independently and selects one at inference by the nearest domain centroid, obtained by clustering frozen features.
HiDe-Prompt~\cite{hideprompt} separates task inference from within-task prediction and uses stored per-class statistics of both the frozen and the prompted representations to train a task selector and a final classifier over all arrived classes, both updated as tasks arrive.
\rtr instead learns both decision rules as separate refits of the text-derived class prototypes, one over all arrived classes in the shared frozen space for routing and one in the adapted space of each task for recognition.

\parlabel{Representation and classifier in few-shot adaptation.}
In CLIP, the text encoder provides the classifier weights from class names, so limited supervision can be used to adapt the representation, the classifier, or both.
CoOp~\cite{coop} learns context tokens for the text classifier, CLIP-Adapter~\cite{clipadapter} adds residual adapters to the features, and Tip-Adapter~\cite{tipadapter} adds a cache of support features to the zero-shot prediction without training.
TaskRes~\cite{taskres} learns a residual on the text classifier, and CLAP~\cite{clap} and LP++~\cite{lpplusplus} fit linear probes anchored to the text embeddings.
The refits of \rtr take this residual form.
In sequential adaptation, CLAP4CLIP~\cite{clap4clip} learns task-specific distributions over visually guided text features and regularizes their drift with pre-trained language knowledge, and LADA~\cite{lada} adapts the text encoder while adding label-specific visual features, so both the visual representation and the text-derived classifier are adapted.
\Cref{sec:analysis} examines their effect on routing and recognition.

\section{Preliminary Analysis}
\label{sec:analysis}

A modular few-shot CL method must improve within-task recognition from a few examples and also select the task of each input.
We study the effect of representation adaptation through two questions.
\emph{(1) Does a representation that improves recognition also improve task selection?}
\emph{(2) How does the recognition gain from adaptation depend on the classifier paired with it?}
Experiments use the 1-shot and 16-shot settings of X-TAIL with three draws of the training examples, and every compared condition within a run uses the same examples.

\subsection{Does better recognition imply better selection?}
\label{sec:analysis_routing}

Answering the first question requires measuring the two roles separately, since final accuracy mixes task-selection errors with within-task recognition errors.
\emph{Oracle recognition accuracy} is the accuracy within the ground-truth task when that task is given, \ie, recognition with selection errors removed.
\emph{Routing accuracy} is the fraction of inputs whose ground-truth task is selected.

We measure both roles in two visual representations.
\emph{Frozen} is the pre-trained visual encoder without any update.
\emph{Joint} adds a visual adapter to the frozen encoder and trains it for classification on the training examples of all ten X-TAIL tasks at once.
This condition favors representation adaptation and serves as a diagnostic rather than as a method.
In each representation we fit a classifier and a router with the same procedure, so neither representation is disadvantaged by a router fitted in the other.

\begin{table}[t]
\centering
\small
\setlength{\tabcolsep}{4pt}
\begin{tabular}{clcc}
\toprule
Shot & Measure & \emph{Frozen} & \emph{Joint} \\
\midrule
\multirow{2}{*}{1}  & Oracle recognition & 71.52 \(\pm\) 0.70 & 72.54 \(\pm\) 0.50 \\
                    & Routing            & 97.25 \(\pm\) 0.23 & 96.97 \(\pm\) 0.12 \\
\midrule
\multirow{2}{*}{16} & Oracle recognition & 83.18 \(\pm\) 0.17 & 84.40 \(\pm\) 0.09 \\
                    & Routing            & 99.18 \(\pm\) 0.05 & 99.14 \(\pm\) 0.06 \\
\bottomrule
\end{tabular}
\caption{Effect of representation adaptation on recognition and task selection. A classifier and a router are trained in each representation space. Oracle recognition and routing accuracy (\%), mean \(\pm\) standard deviation over three runs.}
\label{tab:frozen_joint}
\end{table}

\emph{Joint} improved oracle recognition over \emph{Frozen} in both settings but did not improve routing (\cref{tab:frozen_joint}).
Both routed near 97\% at 1 shot and above 99\% at 16 shots, so the frozen representation already routed accurately.
\emph{Routing can therefore stay in the shared frozen representation, and adaptation can serve recognition alone.}

\subsection{Is the adaptation gain classifier-dependent?}
\label{sec:analysis_classifier}

As adaptation affects the two roles differently, the second question concerns recognition and the classifier paired with the adapted representation.
CLIP classifies by the cosine similarity between visual features and text prototypes, so recognition is determined by the representation and the classifier together.
For each task we train an independent visual adapter and form four conditions from two factors, visual adaptation and \emph{classifier refit} (\cref{tab:abcd}).
A and C keep the text prototypes adapted to the training images, and B and D refit the classifier in the frozen and in the adapted space, respectively.
All four conditions share one router fitted in the frozen space, and C and D share the adapter.

\begin{table}[t]
\centering
\small
\setlength{\tabcolsep}{3.5pt}
\begin{tabular}{clccc}
\toprule
Cond. & Repr. & Refit & 1-shot & 16-shot \\
\midrule
A & \emph{Frozen}  & \no  & 67.72 \(\pm\) 0.86 & 82.30 \(\pm\) 0.04 \\
B & \emph{Frozen}  & \yes & 69.68 \(\pm\) 0.78 & 82.68 \(\pm\) 0.21 \\
C & Adapted & \no  & 68.10 \(\pm\) 0.35 & 82.75 \(\pm\) 0.07 \\
D & Adapted & \yes & \textbf{70.76 \(\pm\) 0.69} & \textbf{84.01 \(\pm\) 0.09} \\
\bottomrule
\end{tabular}
\caption{Recognition under different representations and classifier training. Repr.\ is the visual representation (\emph{Frozen} keeps the encoder fixed) and Refit denotes classifier refit. Final accuracy (\%) with the same router, mean \(\pm\) standard deviation over three runs. Differences in the text use unrounded means.}
\label{tab:abcd}
\end{table}

\begin{figure}[t]
\centering
\includegraphics[width=\linewidth]{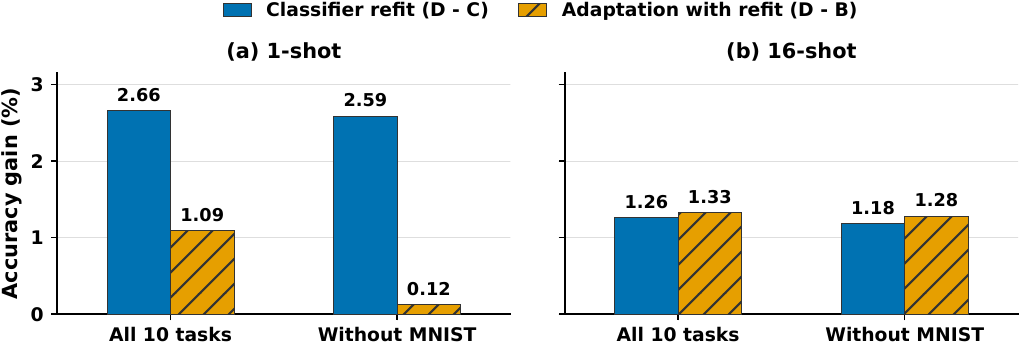}
\caption{Gains from classifier refit and from representation adaptation. (a) 1-shot, (b) 16-shot. D\(-\)C is the refit gain on the same adapted representation, and D\(-\)B is the adaptation gain after a classifier is refitted in each space. Bars are mean accuracy differences (\%) over all tasks and over all tasks except MNIST, with conditions as in \cref{tab:abcd}.}
\label{fig:gain}
\end{figure}

With the text-adapted prototypes held fixed, adaptation gained 0.39\% and 0.45\% (C\(-\)A) at 1 and 16 shots.
When the classifier was instead refitted in each space, the same adaptation gained 1.09\% and 1.33\% (D\(-\)B).
Both B and D reached 100\% training accuracy, yet D had the higher oracle recognition accuracy on the test examples (\suppmat).
The benefit of an adapter thus depends on how its classifier is fitted.
On the same adapted representation, refitting the classifier alone gained 2.66\% and 1.26\% (D\(-\)C; \cref{fig:gain}), and refitting also improved recognition in the frozen space (B\(>\)A), so the refit gain appears in both spaces.

The adaptation gain, however, depended on the task composition.
At 1 shot it was concentrated on MNIST, whose exclusion reduced D\(-\)B from 1.09\% to 0.12\%, while at 16 shots the gain was 1.28\% without MNIST versus 1.33\% with it.
D\(-\)C remained at 2.59\% and 1.18\% without MNIST.
\emph{A classifier refitted in the adapted space gave a consistent gain and raised the gain from adaptation, which itself varied with the shots and the task composition.}

\subsection{Design implications}
\label{sec:analysis_principles}

The two analyses lead to two design choices.
\emph{(1) Routing keeps the shared frozen representation and refits only its selection criterion.}
The frozen representation routed as well as the adapted one, in line with the common practice of selecting the task from frozen features, so routing need not follow the adaptation.
Keeping it in the shared frozen space also allows the frozen features of all arrived tasks to be stored once and the selection criterion to be refitted over all arrived classes whenever a task arrives, while recognition learns a representation per task.
This decouples routing from adaptation.
\emph{(2) Each adapted representation is paired with a classifier refitted in its space.}
The refit gave a consistent gain on the adapted representation and raised the gain from adaptation, so the adapter of each task is stored with a classifier refitted in its space.

\section{Route-then-Refine}
\label{sec:method}

\begin{figure*}[t]
\centering
\includegraphics[width=\textwidth]{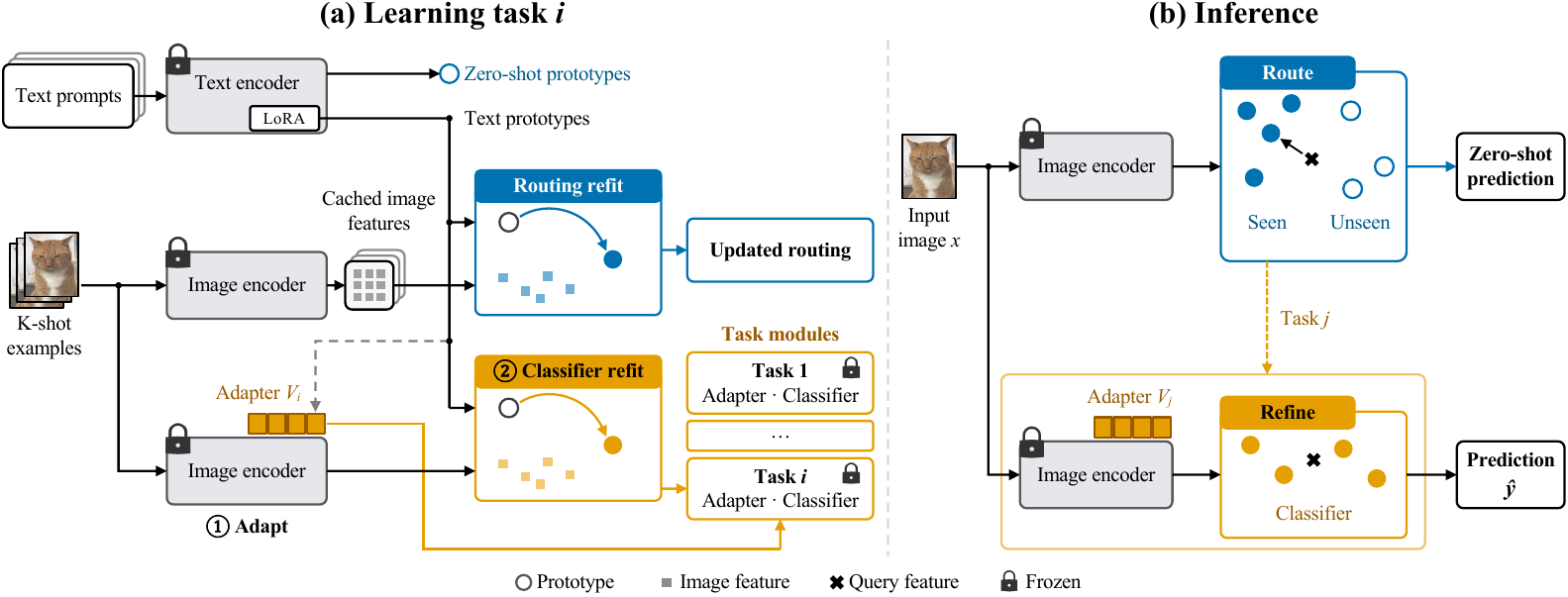}
\caption{Overview of Route-then-Refine. (a) When task \(i\) arrives, the text prototypes are learned and routing is refitted on the frozen features stored from the \(K\)-shot examples of all arrived tasks. In the recognition path, the adapter \(V_i\) is trained, the classifier is refitted in its space, and the two modules are stored together. (b) Inference on X-TAIL, in which the classes of the selected task are the final candidates. The task is selected in the shared frozen space. \emph{Seen} denotes tasks that have arrived and \emph{Unseen} those that have not. A \emph{Seen} task is recognized with its adapter and classifier, and an \emph{Unseen} task falls back to the zero-shot prediction. Gray dashed lines mark the text prototypes used as the target of adapter training; orange dashed lines mark module selection; locks mark frozen parameters.}
\label{fig:overview}
\end{figure*}

Route-then-Refine (\rtr) is a modular CL method that implements the two design choices of \cref{sec:analysis_principles} (\cref{fig:overview}).
It selects the task of an input in a shared frozen visual space (\emph{Route}) and refines the class prediction with the representation and classifier learned for that task (\emph{Refine}).
Text prototypes are the shared starting point of both paths.
From them, training derives a selection criterion over all arrived classes and a recognition module for each task.

Tasks arrive in the order \(i=1,\ldots,T\), and task \(i\) provides a class set \(\Cset_i\) and a training set \(\Sset_i\) with \(K\) examples per class.
Text adaptation, routing refit, visual adaptation, and classifier refit for task \(i\) draw their new training data from \(\Sset_i\) alone, and no additional images are acquired.

\subsection{Text prototype adaptation}
\label{sec:method_text}

\rtr first adapts the text prototypes of the current class names to the training images, so that the decision rule inherited from zero-shot CLIP reflects the observed examples.
Adapting the text encoder first gives both paths a common anchor.
The weights of the text encoder stay frozen, and LoRA~\cite{lora} parameters are learned on top of them, gated so that the update applies only to the subword tokens of the class name and the EOS token.
Let \(f_0\) denote the frozen visual encoder.
Each training step uses the features \(f_0(x)\) of the current images together with one stored feature per past class, drawn at every step.
It minimizes a weighted cross-entropy over all arrived classes, in which the past prototypes are fixed and only the current prototypes are learned.
The resulting prototype \(p_c\) of class \(c\) is held fixed thereafter, and both refits learn their shifts from it, while the original zero-shot prototype \(p_c^{\zs}\) is kept separately as the regularization target of the shifts (\cref{eq:refit}) and as the prototype of classes whose tasks have not yet arrived.

\subsection{Route: routing refit in the frozen space}
\label{sec:method_route}

Routing operates on frozen features, which \rtr stores for every training image of every arrived task.
Let \(\Cset_{\le i}=\bigcup_{k\le i}\Cset_k\) be the classes that have arrived up to step \(i\) and \(\Aset_{\le i}=\{(f_0(x),y):(x,y)\in\bigcup_{k\le i}\Sset_k\}\) the stored features with labels.
The text prototypes are kept fixed.
Each arrived class \(c\) has a learnable shift \(\delta_c^{(i)}\), and its routing prototype is \(r_c^{(i)}=p_c+\delta_c^{(i)}\).
This \emph{routing refit} adjusts the routing prototypes of all arrived classes jointly, so past and current classes compete under one selection criterion.
Because features rather than images are stored, past images are never re-encoded and the refit optimizes only the shifts.

Both refits in \rtr minimize one objective \(\Jobj\) that combines a cross-entropy term with two regularizers on the prototype shift.
For a feature--label set \(\Zset\), a candidate set \(\Cset\), prototypes \(P=\{p_c\}_{c\in\Cset}\), and shifts \(U=\{U_c\}_{c\in\Cset}\),
\begin{equation}
\begin{aligned}
\Jobj(U;\Zset,\Cset,P)
={}&\frac{1}{|\Zset|}\sum_{(z,y)\in\Zset}\ell(z,y;P+U,\Cset)\\
&+\frac{\lambda_{\mathrm{reg}}}{|\Cset|d}\sum_{c\in\Cset}\|U_c\|_2^2\\
&+\frac{\lambda_{\zs}}{|\Cset|}\sum_{c\in\Cset}\bigl[1-\cos(p_c+U_c,p_c^{\zs})\bigr],
\end{aligned}
\label{eq:refit}
\end{equation}
where \(\ell(z,y;P,\Cset)\) denotes the cross-entropy over the logits \(s\cos(z,p_c)\) for \(c\in\Cset\), \(s\) is the pre-trained logit scale of CLIP, and \(d\) is the feature dimension.
\(\lambda_{\mathrm{reg}}\) penalizes the shift magnitude and \(\lambda_{\zs}\) the angular deviation from the zero-shot prototype.
The two terms are averaged over shift elements and over classes, respectively.
The cross-entropy term moves each prototype toward the features of its class and away from those of other classes.
At every arrival, \(\delta^{(i)}\) is re-initialized to zero and \(\Jobj(\delta^{(i)};\Aset_{\le i},\Cset_{\le i},P)\) is minimized over the stored features of all arrived tasks.

\subsection{Refine: per-task adapter and classifier refit}
\label{sec:method_refine}

The recognition path refines the prediction of the current task in two steps.
It first adapts the representation with a task-specific adapter and then refits the classifier in the adapted space.
The adapter \(V_i\) is trained with the backbone frozen.
With \(f_i\) denoting the adapted encoder, the loss is
\begin{equation}
\mathcal L_{\mathrm{adapt}}(V_i)=\frac{1}{|\Sset_i|}\sum_{(x,y)\in\Sset_i}\ell\bigl(f_i(x),y;P,\Cset_i\bigr),
\label{eq:adapt}
\end{equation}
with the current classes \(\Cset_i\) as candidates and the text-adapted prototypes, without routing shifts, as fixed classifier weights.
The adapter is then frozen, and the \emph{classifier refit} minimizes \(\Jobj(\gamma_i;\Zset_i,\Cset_i,P)\) in \cref{eq:refit} from \(\gamma_i=0\) on \(\Zset_i=\{(f_i(x),y):(x,y)\in\Sset_i\}\), which yields the recognition prototypes \(q_c=p_c+\gamma_{i,c}\) for \(c\in\Cset_i\).

The two refits share \cref{eq:refit} but differ in update scope, which decouples routing from adaptation.
The routing refit updates the selection criterion over all arrived classes in the frozen space, and the classifier refit learns the within-task criterion in the adapted space of one task.
The adapter and recognition prototypes of a task are stored as a pair, separately from the routing shift, and never updated again.

The state of \rtr after task \(i\) consists of the text LoRA, the text and routing prototypes of the arrived classes, the stored frozen features, and one adapter--classifier pair per task.
The stored frozen features serve only text adaptation and the routing refit and are not used at inference. The classifier refit instead uses features re-extracted by the adapter of the current task.

\begin{table*}[t]
\centering
\footnotesize
\setlength{\tabcolsep}{3.3pt}
\begin{tabular}{l ccc ccc ccc ccc ccc}
\toprule
\multirow{2}{*}{Method} & \multicolumn{3}{c}{1-shot} & \multicolumn{3}{c}{2-shot} & \multicolumn{3}{c}{4-shot} & \multicolumn{3}{c}{8-shot} & \multicolumn{3}{c}{16-shot} \\
\cmidrule(lr){2-4}\cmidrule(lr){5-7}\cmidrule(lr){8-10}\cmidrule(lr){11-13}\cmidrule(lr){14-16}
 & Transfer & Avg. & Last & Transfer & Avg. & Last & Transfer & Avg. & Last & Transfer & Avg. & Last & Transfer & Avg. & Last \\
\midrule
Zero-shot CLIP~\cite{clip} & 63.5 & 59.5 & 59.5 & 63.5 & 59.5 & 59.5 & 63.5 & 59.5 & 59.5 & \textbf{63.5} & 59.5 & 59.5 & \textbf{63.5} & 59.5 & 59.5 \\
LwF~\cite{lwf}             & 56.4 & 52.1 & 48.5 & 54.2 & 52.4 & 52.0 & 52.0 & 52.7 & 55.6 & 49.8 & 53.0 & 59.2 & 47.7 & 53.2 & 62.8 \\
WiSE-FT~\cite{wiseft}      & 63.1 & 51.2 & 52.0 & 60.4 & 51.8 & 53.5 & 57.7 & 52.6 & 55.0 & 55.0 & 53.4 & 56.5 & 52.3 & 54.2 & 58.0 \\
ZSCL~\cite{zscl}           & 62.1 & 57.2 & 58.1 & 61.3 & 57.9 & 59.4 & 60.5 & 58.6 & 60.7 & 59.8 & 59.3 & 62.0 & 59.0 & 60.0 & 63.4 \\
MoE-Adapters~\cite{moeadapters} & 63.5 & 59.5 & 58.8 & 61.6 & 60.4 & 61.7 & 59.7 & 61.2 & 64.6 & 57.8 & 62.1 & 67.5 & 56.0 & 63.0 & 70.5 \\
DAC~\cite{dac}             & 64.0 & 60.9 & 62.5 & 63.8 & 63.3 & 66.3 & 63.6 & 65.8 & 70.1 & \textbf{63.5} & 68.2 & 73.9 & 63.3 & 70.7 & 77.8 \\
Primal-RAIL~\cite{rail}    & 61.5 & 61.3 & 64.6 & 61.5 & 63.7 & 68.8 & 61.5 & 66.2 & 73.0 & 61.5 & 68.6 & 77.2 & 61.5 & 71.1 & 81.4 \\
Dual-RAIL~\cite{rail}      & 61.5 & 60.0 & 63.0 & 61.5 & 62.8 & 67.8 & 61.5 & 65.6 & 72.6 & 61.5 & 68.4 & 77.4 & 61.5 & 71.3 & 82.3 \\
S-Prompts~\cite{sprompts}  & 60.8 & 58.4 & 60.4 & 60.8 & 59.8 & 63.0 & 60.8 & 61.3 & 65.6 & 60.8 & 62.7 & 68.2 & 60.8 & 64.2 & 70.8 \\
HiDe-Prompt~\cite{hideprompt} & 60.8 & 58.5 & 59.1 & 60.8 & 61.1 & 64.1 & 60.8 & 63.8 & 69.1 & 60.8 & 66.5 & 74.1 & 60.8 & 69.2 & 79.2 \\
CLAP4CLIP~\cite{clap4clip} & 60.8 & 58.2 & 58.5 & 60.8 & 59.3 & 61.6 & 60.8 & 60.4 & 64.7 & 60.8 & 61.5 & 67.8 & 60.8 & 62.6 & 71.0 \\
LADA~\cite{lada}           & 62.4 & 60.9 & 64.6 & 62.2 & 63.8 & 69.2 & 62.0 & 66.8 & 73.8 & 61.8 & 69.7 & 78.4 & 61.5 & 72.7 & 83.1 \\
\midrule
\rtr (ours)                & \textbf{64.5} & \textbf{65.1} & \textbf{70.0} & \textbf{64.0} & \textbf{68.0} & \textbf{74.2} & \textbf{64.2} & \textbf{70.9} & \textbf{78.5} & 62.5 & \textbf{72.2} & \textbf{81.1} & 61.6 & \textbf{73.6} & \textbf{84.1} \\
\bottomrule
\end{tabular}
\caption{Few-shot CL on X-TAIL, single runs. Transfer, Average, and Last accuracy (\%). Bold marks the highest value per shot and metric.}
\label{tab:xtail}
\end{table*}

\subsection{Training and inference}
\label{sec:method_inference}

When task \(i\) arrives, \rtr runs text adaptation, the routing refit, adapter training, and the classifier refit in this order.
The two refits use a fixed number of steps.
Adapter training uses a \emph{convergence-threshold per-task budget} (CTPB), which assigns each task a step budget from a reference budget for the whole sequence, with a fixed minimum per task.
After the minimum number of steps, a plateau in training accuracy starts the final decay of the learning rate, so a task that fits quickly ends early and the steps saved remain available to later tasks.
The \suppmat{} gives the rule and its constants.

Inference first selects the task from the frozen feature \(f_0(x)\).
The candidates are all classes \(\Cset_{\mathrm{all}}=\bigcup_{k=1}^{T}\Cset_k\).
Tasks that have arrived up to step \(i\), and their classes, are \emph{Seen}, and the rest, known by name only, are \emph{Unseen}.
Routing scores use the routing prototypes for \emph{Seen} classes and the zero-shot prototypes for \emph{Unseen} classes, so the classes of all tasks enter a single arg\,max:
\begin{equation}
a_c^{(i)}(x)=
\begin{cases}
\dfrac{s}{\tau}\cos\bigl(f_0(x),r_c^{(i)}\bigr), & c\in\Cset_{\le i},\\[6pt]
s\cos\bigl(f_0(x),p_c^{\zs}\bigr), & c\in\Cset_{\mathrm{all}}\setminus\Cset_{\le i}.
\end{cases}
\label{eq:route}
\end{equation}
Since \emph{Seen} prototypes are refitted and \emph{Unseen} ones are not, the temperature \(\tau\) calibrates the score scale between them.
It is selected once on a separate benchmark (\cref{sec:exp_setup}) and kept fixed afterward.
With \(\pi(c)\) the task of class \(c\), the selected task is \(j=\pi\bigl(\argmax_{c\in\Cset_{\mathrm{all}}}a_c^{(i)}(x)\bigr)\).

We describe inference for X-TAIL, where the classes of the selected task are the final candidates.
MTIL fixes the candidates to the classes of the evaluation dataset, and the \suppmat{} describes its protocol-specific inference.
For a \emph{Seen} task (\(j\le i\)), Refine encodes the image with the adapted encoder \(f_j\) and compares it with the recognition prototypes of the same space:
\begin{equation}
\hat y=\argmax_{c\in\Cset_j} s\cos\bigl(f_j(x),q_c\bigr).
\label{eq:predict}
\end{equation}
For an \emph{Unseen} task, the zero-shot prediction with \(f_0\) and \(p_c^{\zs}\) is used.
Inference involves no test-time optimization.
The \suppmat{} gives pseudo-code for training and inference and the remaining implementation details.

\section{Experiments}
\label{sec:exp}

\begin{table*}[t]
\centering
\footnotesize
\setlength{\tabcolsep}{9pt}
\begin{tabular}{l ccc ccc ccc}
\toprule
\multirow{2}{*}{Method} & \multicolumn{3}{c}{1-shot} & \multicolumn{3}{c}{3-shot} & \multicolumn{3}{c}{5-shot} \\
\cmidrule(lr){2-4}\cmidrule(lr){5-7}\cmidrule(lr){8-10}
 & Transfer & Avg. & Last & Transfer & Avg. & Last & Transfer & Avg. & Last \\
\midrule
Zero-shot CLIP~\cite{clip} & 69.9 & 65.8 & 65.8 & 69.9 & 65.8 & 65.8 & 69.9 & 65.8 & 65.8 \\
WiSE-FT~\cite{wiseft}      & 68.2 & 63.5 & 64.1 & 63.0 & 63.6 & 68.0 & 57.7 & 63.7 & 71.9 \\
ZSCL~\cite{zscl}           & 67.5 & 62.4 & 63.1 & 66.4 & 63.4 & 65.2 & 65.3 & 64.4 & 67.4 \\
MoE-Adapters~\cite{moeadapters} & 69.0 & 66.1 & 65.5 & 69.0 & 68.7 & 70.8 & 68.9 & 71.4 & 76.1 \\
DAC~\cite{dac}             & 68.8 & 66.6 & 66.6 & 68.4 & 69.8 & 72.2 & 67.9 & 73.0 & 77.9 \\
Primal-RAIL~\cite{rail}    & 64.7 & 61.2 & 63.4 & 67.0 & 66.5 & 70.3 & 69.4 & 71.9 & 77.2 \\
Dual-RAIL~\cite{rail}      & 64.7 & 60.3 & 62.2 & 67.0 & 66.3 & 70.0 & 69.4 & 72.3 & 77.9 \\
S-Prompts~\cite{sprompts}  & 64.7 & 59.8 & 60.8 & 64.7 & 61.7 & 65.1 & 64.7 & 63.7 & 69.4 \\
HiDe-Prompt~\cite{hideprompt} & 64.7 & 60.5 & 61.2 & 64.7 & 63.9 & 66.7 & 64.7 & 67.3 & 72.3 \\
CLAP4CLIP~\cite{clap4clip} & 64.7 & 58.4 & 59.0 & 64.7 & 60.8 & 63.2 & 64.7 & 63.2 & 67.5 \\
LADA~\cite{lada}           & \textbf{70.0} & 64.3 & 63.0 & 70.0 & 67.9 & 69.7 & 70.0 & 71.6 & 76.4 \\
\midrule
\rtr (ours)                & \textbf{70.0} & \textbf{67.7} & \textbf{68.6} & \textbf{70.2} & \textbf{71.7} & \textbf{76.1} & \textbf{70.1} & \textbf{73.2} & \textbf{79.1} \\
\bottomrule
\end{tabular}
\caption{Few-shot CL on MTIL, single runs. Transfer, Average, and Last accuracy (\%). Bold marks the highest value per shot and metric.}
\label{tab:mtil}
\end{table*}

\subsection{Evaluation setup}
\label{sec:exp_setup}

\parlabel{Benchmarks and metrics.}
We evaluate on X-TAIL~\cite{rail} with \(K\in\{1,2,4,8,16\}\) and MTIL~\cite{zscl} with \(K\in\{1,3,5\}\) training examples per class.
X-TAIL presents Aircraft~\cite{aircraft}, Caltech101~\cite{caltech101}, DTD~\cite{dtd}, EuroSAT~\cite{eurosat}, Flowers~\cite{flowers}, Food101~\cite{food}, MNIST~\cite{mnist}, Pets~\cite{oxfordpet}, Cars~\cite{cars}, and SUN397~\cite{sun397} in this order, and MTIL inserts CIFAR100~\cite{cifar100} after Caltech101 and evaluates each dataset with its own label space.
Both protocols provide the class names and the task composition in advance and release the training images of a task only when it arrives, and all compared methods operate with the same information.
Following~\cite{zscl,rail}, we report \emph{Transfer}, the accuracy on tasks before they are learned, \emph{Average}, the mean over all evaluation stages, and \emph{Last}, the final accuracy after the last task.

\parlabel{Compared methods and implementation.}
We use OpenAI CLIP~\cite{clip} with the ViT-B/16~\cite{vit} backbone as the pre-trained model for all methods.
We compare with Zero-shot CLIP, LwF~\cite{lwf}, WiSE-FT~\cite{wiseft}, ZSCL~\cite{zscl}, MoE-Adapters~\cite{moeadapters}, DAC~\cite{dac}, Primal-RAIL and Dual-RAIL~\cite{rail}, S-Prompts~\cite{sprompts}, HiDe-Prompt~\cite{hideprompt}, CLAP4CLIP~\cite{clap4clip}, and LADA~\cite{lada}, where LwF is evaluated on X-TAIL only.
All methods share the pre-trained weights, task order, and training examples per shot and are run from their public implementations, except the values that~\cite{lada,rail} report at 16 shots on X-TAIL and 5 shots on MTIL.
S-Prompts, HiDe-Prompt, and CLAP4CLIP, originally reported on other benchmarks, are run under the same protocol.

\parlabel{Hyperparameter selection.}
The temperature \(\tau\), the regularization coefficients, and the CTPB constants were selected on Split ImageNet-R~\cite{dualprompt} before evaluation on X-TAIL and MTIL, and the remaining hyperparameters follow prior work.
The selected values, including \(\tau=1.1\), and the shot-wise rules for batch size and reference budget are fixed in advance for every shot setting and evaluation stage of both benchmarks.
No hyperparameter of \rtr was tuned on X-TAIL or MTIL.
The baselines follow their published configurations with the few-shot adjustments described in the \suppmat, which also describes the inference protocol on MTIL.

\subsection{Few-shot CL performance}
\label{sec:exp_main}

\parlabel{X-TAIL.}
At every shot, \rtr obtains the highest Average and Last among the compared methods (\cref{tab:xtail}).
The Last margin is largest at 1 shot.
Over the strongest baseline at each shot, the Last margin is 5.4, 5.0, 4.7, 2.7, and 1.0\% for 1/2/4/8/16 shots, and the 1-shot Last reaches 70.0\%.
Over three draws of the training examples at every shot of both benchmarks, the standard deviation of Last is at most 0.7\%, and \rtr keeps the highest Average and Last in the four settings where all compared methods are repeated over training seeds (\suppmat).
\rtr has the highest Transfer at 1/2/4 shots, while Zero-shot CLIP and DAC transfer better at 8 and 16 shots.

\parlabel{MTIL.}
\rtr also obtains the highest Average and Last at 1/3/5 shots (\cref{tab:mtil}).
The Last margin over the strongest baseline is 2.0, 3.9, and 1.2\% at 1/3/5 shots, and the Average margin over DAC, the strongest baseline in Average, is 1.1, 1.9, and 0.2\%.
Transfer stays at the zero-shot level (70.0--70.2\% versus 69.9\%), differing only when an image of a not-yet-arrived dataset is routed to a learned adapter instead of the zero-shot path.

\subsection{Ablation study}
\label{sec:exp_ablation}

Removing any component of \rtr lowers Last at both 1 and 16 shots (\cref{tab:ablation}).
Removing Refine entirely, \ie, both the adapter and the classifier refit, costs 2.60\% and 1.80\% at 1 and 16 shots.
Removing only the classifier refit costs 2.21\% and 1.28\%, and removing only the adapter costs 1.02\% and 1.19\%, so both parts of Refine contribute to the gain over the variant without it.

\begin{table}[h]
\centering
\small
\setlength{\tabcolsep}{4pt}
\begin{tabular}{cccc cc}
\toprule
\multirow{2}{*}{\makecell{Text\\adapt.}} & \multirow{2}{*}{\makecell{Routing\\refit}} & \multirow{2}{*}{\makecell{Visual\\adapter}} & \multirow{2}{*}{\makecell{Classifier\\refit}} & \multicolumn{2}{c}{Last (\%)} \\
\cmidrule(lr){5-6}
 & & & & 1-shot & 16-shot \\
\midrule
\no  & \yes & \yes & \yes & 69.75 & 83.82 \\
\yes & \no  & \yes & \yes & 69.08 & 83.68 \\
\yes & \yes & \no  & \no  & 67.39 & 82.29 \\
\yes & \yes & \no  & \yes & 68.97 & 82.90 \\
\yes & \yes & \yes & \no  & 67.78 & 82.81 \\
\midrule
\yes & \yes & \yes & \yes & \textbf{69.99} & \textbf{84.09} \\
\bottomrule
\end{tabular}
\caption{X-TAIL Last accuracy (\%) with components of \rtr removed. Removing text adaptation retrains the whole subsequent path, and removing the routing refit keeps the recognition modules and applies no routing shift. Single runs. The last four rows share the router and text prototypes and correspond to conditions A to D of \cref{tab:abcd}, which reports three-run means.}
\label{tab:ablation}
\end{table}

\Cref{tab:shots} extends the comparison to every shot for the two shared components.
Removing the routing refit with the recognition modules unchanged costs 0.41--1.64\%.
Removing text adaptation, which leaves the zero-shot prototypes as the anchor of both refits and of adapter training, costs 0.21--0.27\%, the smallest effect but a consistent one.
At the final stage, the examples that routing missed but the correct module would classify correctly are 1.8--2.0\% (1 shot) and 0.5--0.6\% (16 shots) of all test examples, against 25.7--27.3\% and 15.1--15.3\% that fail recognition after correct routing.
Routing errors are thus few, but each yields a wrong prediction, since recognition is restricted to the selected task.

\begin{table}[h]
\centering
\small
\setlength{\tabcolsep}{5pt}
\begin{tabular}{cccc}
\toprule
\(K\) & \rtr & w/o routing refit & w/o text adaptation \\
\midrule
1  & 69.99 & 69.08 (\(-\)0.91) & 69.75 (\(-\)0.24) \\
2  & 74.17 & 73.23 (\(-\)0.93) & 73.91 (\(-\)0.26) \\
4  & 78.51 & 76.87 (\(-\)1.64) & 78.30 (\(-\)0.21) \\
8  & 81.09 & 80.49 (\(-\)0.60) & 80.85 (\(-\)0.24) \\
16 & 84.09 & 83.68 (\(-\)0.41) & 83.82 (\(-\)0.27) \\
\bottomrule
\end{tabular}
\caption{X-TAIL Last accuracy (\%) at every shot without the routing refit and without text adaptation. Parentheses give the change from the full model.}
\label{tab:shots}
\end{table}

\subsection{Additional studies}
\label{sec:exp_additional}

\parlabel{Sequential behavior.}
On X-TAIL, because past recognition modules are frozen, the accuracy of a past task can change only through routing.
\Cref{tab:bwt} reports backward transfer (BWT) and the largest drop of any past task from its previous peak over three runs.
At 1 shot BWT is positive because examples misrouted right after their task arrived are recovered when the selection criterion is refitted at later arrivals.
At 16 shots BWT ranges from \(-\)0.11\% to 0.00\%, yet individual tasks still drop by up to 0.77\% from their peak.
Freezing the modules fixes the recognition functions, but the prediction can still change with the routing decision.

\begin{table}[h]
\centering
\small
\setlength{\tabcolsep}{5pt}
\begin{tabular}{cccc}
\toprule
Shot & Run & BWT & Largest drop \\
\midrule
1  & 1 / 2 / 3 & \(+\)3.36 / \(+\)6.61 / \(+\)7.34 & 0.18 / 0.26 / 1.30 \\
16 & 1 / 2 / 3 & \(+\)0.00 / \(-\)0.11 / \(-\)0.11 & 0.41 / 0.65 / 0.77 \\
\bottomrule
\end{tabular}
\caption{Prediction changes on past tasks. BWT and the largest per-task drop (\%) from its previous peak on X-TAIL, for three runs with different draws of the training examples.}
\label{tab:bwt}
\end{table}

\parlabel{Intermediate shots.}
\Cref{tab:midshot_main} repeats the four conditions of \cref{sec:analysis_classifier} at 2, 4, and 8 shots.
Condition D obtains the highest Last at every shot.
The refit gain on the adapted representation (D\(-\)C) stays between 1.2\% and 2.2\%, the same pattern as in the 1-shot and 16-shot settings.

\begin{table}[h]
\centering
\small
\setlength{\tabcolsep}{6pt}
\begin{tabular}{ccccc}
\toprule
\(K\) & A & B & C & D \\
\midrule
2 & 71.32 & 72.68 & 71.99 & \textbf{74.17} \\
4 & 76.21 & 77.61 & 76.61 & \textbf{78.51} \\
8 & 78.86 & 79.92 & 79.92 & \textbf{81.09} \\
\bottomrule
\end{tabular}
\caption{Conditions A to D of \cref{tab:abcd} at intermediate shots. X-TAIL Last accuracy (\%) of single runs.}
\label{tab:midshot_main}
\end{table}

\parlabel{Training schedule.}
To check whether the gains depend on the CTPB schedule, we replace it with 40 fixed epochs per task (\cref{tab:fixedepoch_main}).
With fixed epochs, \rtr still obtains higher Last than LADA at every shot, and the default schedule is a further 0.1--0.8\% higher.
Applied to LADA, CTPB adds 0.1--0.5\%, and \rtr remains higher at every shot, so its advantage holds under both tested schedules.

\begin{table}[h]
\centering
\small
\setlength{\tabcolsep}{3.5pt}
\begin{tabular}{lccccc}
\toprule
Method & 1-shot & 2-shot & 4-shot & 8-shot & 16-shot \\
\midrule
LADA                   & 64.6 & 69.2 & 73.8 & 78.4 & 83.1 \\
LADA, CTPB             & 64.8 & 69.6 & 74.3 & 78.7 & 83.2 \\
\midrule
\rtr, fixed 40 epochs  & 69.9 & 73.4 & 78.0 & 80.5 & 84.0 \\
\rtr, CTPB (default)   & \textbf{70.0} & \textbf{74.2} & \textbf{78.5} & \textbf{81.1} & \textbf{84.1} \\
\bottomrule
\end{tabular}
\caption{X-TAIL Last accuracy (\%) with fixed adapter epochs instead of CTPB. CTPB gives LADA small gains.}
\label{tab:fixedepoch_main}
\end{table}

\parlabel{Change of the pre-trained model.}
With MetaCLIP~\cite{metaclip} in place of OpenAI CLIP on the same ViT-B/16 architecture (\cref{tab:metaclip}), \rtr obtains the highest Transfer, Average, and Last at both shots.
The 1-shot Last margin over the strongest baseline grows to 5.8\%, and the 16-shot Last reaches 85.6\%, 0.8\% above LADA, so the gains are not specific to OpenAI CLIP.

\begin{table}[h]
\centering
\footnotesize
\setlength{\tabcolsep}{3pt}
\begin{tabular}{l ccc ccc}
\toprule
\multirow{2}{*}{Method} & \multicolumn{3}{c}{1-shot} & \multicolumn{3}{c}{16-shot} \\
\cmidrule(lr){2-4}\cmidrule(lr){5-7}
 & Transfer & Avg. & Last & Transfer & Avg. & Last \\
\midrule
Zero-shot MetaCLIP    & 65.7 & 61.8 & 61.8 & 65.7 & 61.8 & 61.8 \\
Dual-RAIL~\cite{rail} & 65.0 & 64.3 & 67.7 & 65.0 & 74.8 & 84.5 \\
DAC~\cite{dac}        & 66.5 & 66.7 & 68.2 & 65.8 & 73.1 & 79.6 \\
LADA~\cite{lada}      & 66.3 & 64.1 & 66.8 & 65.7 & 76.0 & 84.8 \\
\midrule
\rtr (ours)           & \textbf{67.0} & \textbf{68.4} & \textbf{74.0} & \textbf{65.9} & \textbf{76.9} & \textbf{85.6} \\
\bottomrule
\end{tabular}
\caption{Few-shot CL on X-TAIL with MetaCLIP ViT-B/16 as the pre-trained model. Transfer, Average, and Last accuracy (\%). Bold marks the highest value per shot and metric.}
\label{tab:metaclip}
\end{table}

\parlabel{Task order.}
Under the second task order of ZSCL~\cite{zscl} on MTIL (\cref{tab:order_main}), Last stays within 0.4\% of the default order at every shot and is never lower, with a final routing accuracy of 97.2--98.9\%.
Transfer is lower (by 4.0--4.3\%) partly because the metric excludes a different first task, Aircraft in Order I and Cars in Order II.

\begin{table}[h]
\centering
\small
\setlength{\tabcolsep}{4pt}
\begin{tabular}{cccc}
\toprule
\(K\) & Order I & Order II & Routing acc. \\
\midrule
1 & 70.0 / 67.7 / 68.6 & 66.0 / 66.9 / 69.0 & 97.2 \\
3 & 70.2 / 71.7 / 76.1 & 65.9 / 71.3 / 76.4 & 98.1 \\
5 & 70.1 / 73.2 / 79.1 & 65.8 / 72.7 / 79.2 & 98.9 \\
\bottomrule
\end{tabular}
\caption{\rtr on MTIL under two task orders. Each cell is Transfer / Average / Last (\%), and Order I is the default order. Routing acc.\ is the final routing accuracy under Order II.}
\label{tab:order_main}
\end{table}

\subsection{Memory usage and deployability}
\label{sec:exp_memory}

\begin{figure}[h]
\centering
\includegraphics[width=\linewidth]{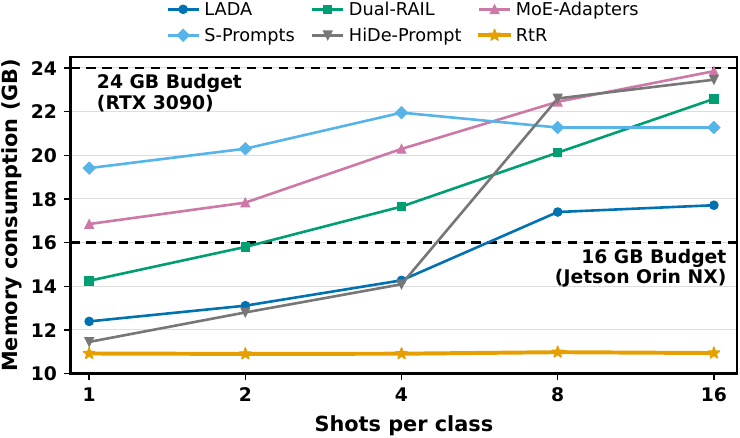}
\caption{Memory usage versus the number of shots. Peak PyTorch allocated memory (GB) on the RTX 3090, including initialization and the whole adaptation process and excluding test evaluation. Dashed lines mark the nominal capacity of the Jetson Orin NX (16\,GB) and the RTX 3090 (24\,GB).}
\label{fig:memory}
\vspace{-10pt}
\end{figure}

A method can adapt on a device only if its peak memory fits~\cite{rep}, and peak memory usually grows with \(K\).
We therefore measure peak memory on X-TAIL as a function of \(K\) on the RTX 3090 (24\,GB) and the Jetson Orin NX (16\,GB) for \rtr, LADA, Dual-RAIL, MoE-Adapters, S-Prompts, and HiDe-Prompt, with batch size matched per shot.
\rtr uses the least memory in every setting on both devices, within 10.90--10.98\,GB from 1 to 16 shots (\cref{fig:memory}; \suppmat).
On the Jetson Orin NX, LADA and HiDe-Prompt run out of memory from 8 shots, Dual-RAIL from 4 shots, and \mbox{MoE-Adapters} and \mbox{S-Prompts} in every setting, while \rtr completes all five on both devices.

\section{Conclusion and Discussion}
\label{sec:conclusion}

We analyzed how representation adaptation serves each role in few-shot CL of VLMs and derived Route-then-Refine, which routes in a shared frozen space and refines each task in its own space.
It reaches state-of-the-art final accuracy on X-TAIL and MTIL, and its low memory usage allows adaptation on the evaluated edge device.
\rtr assumes known class names and stores one feature per training image, which future work may relax. Its scope is cross-domain streams with disjoint class sets, and same-domain tasks and longer streams are not evaluated.
The benefit of an update depends on which role it serves and which classifier uses the adapted representation.

{\small
\bibliographystyle{ieeenat_fullname}
\bibliography{main}
}

\clearpage
\xdef\arxivsupppage{\arabic{page}}
\renewcommand{\maketitlesupplementary}{\setcounter{page}{\arxivsupppage}}
\clearpage
\setcounter{page}{1}
\maketitlesupplementary

\setcounter{section}{0}
\renewcommand{\thesection}{\Alph{section}}
\setcounter{table}{0}
\renewcommand{\thetable}{\suppprefix\arabic{table}}
\setcounter{figure}{0}
\renewcommand{\thefigure}{\suppprefix\arabic{figure}}
\setcounter{equation}{0}
\renewcommand{\theequation}{\suppprefix\arabic{equation}}
\setcounter{algorithm}{0}
\renewcommand{\thealgorithm}{\suppprefix\arabic{algorithm}}
\makeatletter
\setlength{\@fptop}{0pt}\setlength{\@fpbot}{0pt plus 1fil}
\setlength{\@dblfptop}{0pt}\setlength{\@dblfpbot}{0pt plus 1fil}
\makeatother

\section{Algorithm Details}
\label{sec:alg}

\parlabel{Training.}
\Cref{alg:train} lists the training procedure of \rtr.
\(f_0\) is the frozen visual encoder and \(f_i\) the encoder with the task-specific adapter \(V_i\) applied.
\(P_i\), \(R^{(i)}\), and \(Q_i\) denote the sets of text prototypes \(p_c\), routing prototypes \(r_c^{(i)}\), and recognition prototypes \(q_c\), respectively.
\(\Aset_{\le i}\) is the set of frozen features extracted from the \(K\)-shot examples of the arrived tasks, and \(\phi\) denotes the text LoRA parameters.
The two refits call the same sub-procedure \textsc{FitShift} but differ in feature space and candidate classes.
Each call re-initializes the shift and the optimizer, and keeps the input features and the text prototypes fixed.
\(\eta\) and \(N\) are the learning rate and the number of updates of a refit, and the values used are given in \S B.

\begin{algorithm}[!htb]
\caption{\rtr training}
\label{alg:train}
\begin{algorithmic}[1]
\Require Frozen backbone; class composition \(\{\Cset_i\}\); training sets \(\Sset_i\) provided in arrival order; text LoRA \(\phi\); refit hyperparameters \((\eta,N)\); CTPB reference budget \(C\)
\Ensure Routing prototypes \(R^{(i)}\) and recognition-module bank \(B_i\) at each stage
\State \(P_{\zs}\gets\) zero-shot prototypes of the pre-trained text encoder
\State \(\Aset_{\le 0}\gets\emptyset\);\; \(P\gets\emptyset\);\; \(B_0\gets\emptyset\);\; \(u\gets 0\) \Comment{\(u\): adapter steps used so far}
\For{\(i=1,\ldots,T\)}
  \State Receive \(\Sset_i\);\; \(\Aset_i\gets\{(f_0(x),y):(x,y)\in\Sset_i\}\)
  \State Train \(\phi\) on the current image features and replayed features from \(\Aset_{\le i-1}\) \Comment{\cref{eq:textloss}}
  \Statex \hspace{\algorithmicindent}\textit{// one feature per past class drawn at every step;}
  \Statex \hspace{\algorithmicindent}\textit{// start from the previous \(\phi\); past \(P\) fixed; only current prototypes computed from \(\phi\)}
  \State \(P_i\gets\) learned prototypes of the current classes, then frozen
  \State \(P\gets P\cup P_i\);\; \(\Aset_{\le i}\gets\Aset_{\le i-1}\cup\Aset_i\)
  \State \(\delta^{(i)}\gets\textsc{FitShift}(\Aset_{\le i},\Cset_{\le i},P,P_{\zs};\eta,N)\)
  \State \(R^{(i)}\gets\{p_c+\delta_c^{(i)}:c\in\Cset_{\le i}\}\)
  \State Initialize a task-specific adapter \(V_i\)
  \State \(m_i\gets\min(1200,\max(100,\,C-u-100\,(T-i)))\) \Comment{CTPB budget, \cref{eq:schedule}}
  \State Train \(V_i\) on \(\Sset_i\) for at most \(m_i\) steps under CTPB (\S G) \Comment{Eq.~(2); backbone and unshifted \(P_i\) fixed; candidates \(\Cset_i\)}
  \State \(u\gets u+\) steps used for \(V_i\)
  \State Freeze \(V_i\);\; \(\Zset_i\gets\{(f_i(x),y):(x,y)\in\Sset_i\}\)
  \State \(\gamma_i\gets\textsc{FitShift}(\Zset_i,\Cset_i,P_i,P_{\zs};\eta,N)\)
  \State \(Q_i\gets\{p_c+\gamma_{i,c}:c\in\Cset_i\}\)
  \State \(B_i\gets B_{i-1}\cup\{(V_i,Q_i)\}\) \Comment{frozen afterwards}
  \State Provide the current state \((R^{(i)},B_i,P_{\zs})\)
\EndFor
\Statex
\Function{FitShift}{$\Zset,\Cset,P,P_{\zs};\eta,N$}  %
  \State \(U\gets 0\);\; initialize an Adam optimizer on \(U\) with learning rate \(\eta\)
  \For{\(n=1,\ldots,N\)}
    \State Update \(U\) with the gradient of \(\Jobj(U;\Zset,\Cset,P)\) \Comment{Eq.~(1)}
  \EndFor
  \State \Return \(U\)
\EndFunction
\end{algorithmic}
\end{algorithm}

\parlabel{Inference.}
\(\pi(c)\) denotes the task to which class \(c\) belongs and \(s\) the pre-trained logit scale.
The default inference uses the classes of the selected task as the final candidates. The candidates and classifier choice on MTIL are given in \S B.

\begin{algorithm}[!htb]
\caption{\rtr inference}
\label{alg:infer}
\begin{algorithmic}[1]
\Require Image \(x\); stage \(i\); \(R^{(i)}\); recognition-module bank \(B_i\); \(P_{\zs}\); \(f_0\); class composition and mapping \(\pi\); logit scale \(s\); temperature \(\tau\)
\Ensure Predicted class \(\hat y\)
\State \(z_0\gets f_0(x)\)
\For{\(c\in\Cset_{\mathrm{all}}\)}
  \If{\(c\in\Cset_{\le i}\)}
    \State \(a_c\gets s\cos(z_0,r_c^{(i)})/\tau\)
  \Else
    \State \(a_c\gets s\cos(z_0,p_c^{\zs})\)
  \EndIf
\EndFor
\State \(j\gets\pi(\argmax_c a_c)\)
\If{\(j\le i\)}
  \State Select \((V_j,Q_j)\) from \(B_i\);\; \(z\gets f_j(x)\)
  \State \(\hat y\gets\argmax_{c\in\Cset_j}s\cos(z,q_c)\)
\Else
  \State \(\hat y\gets\argmax_{c\in\Cset_j}s\cos(z_0,p_c^{\zs})\)
\EndIf
\State \Return \(\hat y\)
\end{algorithmic}
\end{algorithm}

\section{Implementation Details}
\label{sec:impl}

\parlabel{Text adaptation and refit details.}
\(p_c^{\zs}\) is the zero-shot prototype and \(p_c\) the prototype after text adaptation at arrival, and the base logit is \(s\cos(z,p_c)\).

Every text-adaptation step adds one stored feature per past class to the image batch. Only the current prototypes are learned, and the loss is
\begin{equation}
\begin{aligned}
\mathcal L_{\mathrm{text}}&=
\frac{1}{|B|}\sum_{(z,y)\in B}w_z\,
\mathrm{CE}\bigl((s\cos(z,p_c))_{c\in\Cset_{\le i}},y\bigr),\\
w_z&=\begin{cases}1 & \text{current image feature},\\ 64 & \text{stored past feature},\end{cases}
\end{aligned}
\label{eq:textloss}
\end{equation}
where \(B\) contains the past features in addition to the current image batch, and the denominator is the total number of terms rather than the sum of the weights.
Although past prototypes are fixed, the cross-entropy of past features influences the current LoRA update through competition with the current prototypes.

Routing and classifier refits use Eq.~(1)\ofmainpaper{} with \(\lambda_{\mathrm{reg}}=2.0\) and \(\lambda_{\zs}=0.3\), on L2-normalized features and prototypes, and the visual adapter is trained with Eq.~(2).
Both refits are full-batch optimizations over all extracted features of their inputs, with the shift re-initialized to zero at every refit, and the classifier refit extracts features with a batch size of 64.

\parlabel{Datasets and evaluation protocol.}
All four training stages of a task use the same \(K\) examples per class, and the frozen features replayed from past tasks come from the same examples of those tasks.

X-TAIL~\cite{rail} consists of ten tasks in the order Aircraft~\cite{aircraft}, Caltech101~\cite{caltech101}, DTD~\cite{dtd}, EuroSAT~\cite{eurosat}, Flowers~\cite{flowers}, Food101~\cite{food}, MNIST~\cite{mnist}, Pets~\cite{oxfordpet}, Cars~\cite{cars}, and SUN397~\cite{sun397}, evaluated with \(K\in\{1,2,4,8,16\}\).
MTIL~\cite{zscl} consists of eleven tasks, the ten X-TAIL datasets plus CIFAR100~\cite{cifar100}.
The training order of Order~I, used in \mainpaper, is Aircraft \(\rightarrow\) Caltech101 \(\rightarrow\) CIFAR100 \(\rightarrow\) DTD \(\rightarrow\) EuroSAT \(\rightarrow\) Flowers \(\rightarrow\) Food101 \(\rightarrow\) MNIST \(\rightarrow\) Pets \(\rightarrow\) Cars \(\rightarrow\) SUN397, evaluated with \(K\in\{1,3,5\}\).
Order~II of ZSCL~\cite{zscl} is Cars \(\rightarrow\) Food101 \(\rightarrow\) MNIST \(\rightarrow\) Pets \(\rightarrow\) Flowers \(\rightarrow\) SUN397 \(\rightarrow\) Aircraft \(\rightarrow\) Caltech101 \(\rightarrow\) DTD \(\rightarrow\) EuroSAT \(\rightarrow\) CIFAR100.
\rtr under Order~II is reported in \S D.

For the metrics only, let tasks be indexed \(0,\ldots,T-1\) and \(M_{ij}\) be the accuracy on task \(j\) after training on task \(i\):
\begin{equation}
\begin{aligned}
\mathrm{Transfer}&=\frac{1}{T-1}\sum_{j=1}^{T-1}\frac{1}{j}\sum_{i=0}^{j-1}M_{ij},\\
\mathrm{Average}&=\frac{1}{T^2}\sum_{i=0}^{T-1}\sum_{j=0}^{T-1}M_{ij},\\
\mathrm{Last}&=\frac{1}{T}\sum_{j=0}^{T-1}M_{T-1,j},\\
\mathrm{BWT}&=\frac{1}{T-1}\sum_{j=0}^{T-2}\bigl(M_{T-1,j}-M_{jj}\bigr).
\end{aligned}
\label{eq:metrics}
\end{equation}
Transfer first averages the accuracy of each not-yet-learned task over the preceding stages and then averages over tasks.
All accuracies are reported in \%, and all differences are absolute differences in percentage points rather than relative gains in percent.

\parlabel{Implementation and hyperparameter selection.}
The default pre-trained model is OpenAI CLIP ViT-B/16~\cite{clip,vit} with 224\(\times\)224 input.
The text encoder is adapted with rank-32 LoRA~\cite{lora} on the attention output projection of all twelve text transformer blocks, and the residual is applied only to the subword tokens of the class name and the EOS token.
The text LoRA is initialized at the first task and continues training from the checkpoint of the previous task afterward, while the prototypes of past classes keep the values stored at their arrival.
It is trained with AdamW~\cite{adamw} at a peak learning rate of \(10^{-3}\) and weight decay \(5\times10^{-4}\) under a OneCycleLR schedule, with the epoch count set per dataset and shot.
On X-TAIL, the text epochs for \(K\)=1/2/4/8/16 are 10/20/20/40/40 for Aircraft, 3/5/5/10/10 for Caltech101, Pets, and SUN397, 8/15/15/30/30 for DTD, Flowers, and Cars, 25/50/50/100/100 for EuroSAT, 1/3/3/5/5 for Food101, and 50/100/100/200/200 for MNIST.
On MTIL, the text epochs for \(K\)=1/3/5 are 83/83/66 for Aircraft, Caltech101, CIFAR100, Flowers, and Food101, 200/200/142 for DTD, 1,000 at every \(K\) for EuroSAT and MNIST, 250/250/200 for Pets, 41/41/33 for Cars, and 20/20/16 for SUN397.
These epochs are separate from the CTPB budget of the visual adapter.
The X-TAIL text epochs are inherited from the per-dataset and per-shot epoch counts of the LADA training scripts and are reused with MetaCLIP, and the MTIL text epochs follow a fixed rule that targets about 1,000 updates per task, \(E_{t,K}=\max(1,\lfloor 1000/S_{t,K}\rfloor)\) with \(S_{t,K}=\max(1,\lfloor KN_t/B_K\rfloor)\) steps per epoch, where \(N_t\) is the number of classes of the task and \(B_K\) the text batch size of \cref{tab:schedule_runs}.
The visual adapter adds a low-rank residual \(gBAx\) to the output of each of the last four visual transformer blocks for all tokens, with rank 8, \(A\) initialized by Kaiming uniform, \(B\) by zero, and a learnable scalar gate \(g\) initialized to 1, without an additional \(\alpha/r\) scaling.
It is initialized independently for every task and has 49,156 parameters per task on ViT-B/16, and the adapters and classifiers of past tasks stay frozen.
It is trained with AdamW at a peak learning rate of \(10^{-3}\) and weight decay \(5\times10^{-4}\) under CTPB (\S G).
Both refits use Adam~\cite{adam} at a constant learning rate of \(10^{-3}\) without weight decay for 1,000 steps.
Text adaptation runs in mixed precision, and the visual adapter and the two refits run in full precision.
At inference, the routing logits of \emph{Seen} classes use \(\tau=1.1\).
\ifarxivversion Run 1 is the draw of the training examples reported in the main text, one of three draws used throughout this appendix. Its batch sizes and the adapter training steps that resulted under CTPB are listed in \cref{tab:schedule_runs}.\fi

No hyperparameter of \rtr was selected on X-TAIL or MTIL.
The ranks and learning rates follow the standard values of prior work on CL of VLMs.
The temperature \(\tau\), the regularization coefficients, and the CTPB constants other than the reference budget \(C\), which follows the training length of LADA (\S G), were tuned on Split ImageNet-R~\cite{dualprompt}, a benchmark independent of X-TAIL and MTIL, before evaluation on them.
Split ImageNet-R divides the 200 classes of ImageNet-R into ten tasks of 20 classes, each task with its own class names, and we used the same shot settings as on X-TAIL, \(K\in\{1,2,4,8,16\}\).
For \(\tau\), the candidates \(\{1.0,1.1,1.2,1.5\}\) were compared by end-to-end top-1 accuracy on held-out validation examples of Split ImageNet-R, averaged over all incremental learning stages, and the best value, \(\tau=1.1\), was fixed and applied unchanged to all evaluation stages and shot settings of both benchmarks.
The sensitivity of the X-TAIL test results to \(\tau\) and to the regularization coefficients is reported in \S G.

\begin{table*}[!htb]
\centering
\small
\setlength{\tabcolsep}{4pt}
\begin{tabular}{llcccc}
\toprule
Benchmark & \(K\) & Visual / text batch & Reference budget \(C\) & Visual steps per task & Total visual steps \\
\midrule
X-TAIL & 1  & 8 / 8   & 113  & 100 (all tasks) & 1,000 \\
X-TAIL & 2  & 16 / 16 & 383  & 100 (all tasks) & 1,000 \\
X-TAIL & 4  & 32 / 32 & 649  & 100 (all tasks) & 1,000 \\
X-TAIL & 8  & 64 / 64 & 2,495 & data-dependent & 2,495 \\
X-TAIL & 16 & 64 / 64 & 4,840 & 288--544 & 3,808 \\
MTIL   & 1  & 64 / 8  & 11,000 & 282--313 & 3,168 \\
MTIL   & 3  & 64 / 24 & 11,000 & 283--332 & 3,260 \\
MTIL   & 5  & 64 / 32 & 11,000 & 282--372 & 3,389 \\
\bottomrule
\end{tabular}
\caption{Batch sizes and visual-adapter training lengths of run 1. \(C\) is the reference budget of the schedule in \S G; it is not a hard cap, and the per-task minimum of 100 steps overrides it. For MTIL the budget is not binding, and every X-TAIL task with \(K\le4\) uses the minimum of 100 steps.}
\label{tab:schedule_runs}
\end{table*}

\parlabel{Baseline protocol.}
The compared methods are run from their public implementations on the same OpenAI CLIP ViT-B/16 weights, the same task order, and the same training examples per shot as \rtr, except the values that~\cite{lada,rail} report at 16 shots on X-TAIL and 5 shots on MTIL (Tabs.~3 and~4).
This protocol also covers S-Prompts, HiDe-Prompt, and CLAP4CLIP, which were originally reported on other benchmarks, and LADA on MTIL, since its paper reports X-TAIL only.
On X-TAIL, the training batch size is set to 8, 16, 32, 64, and 64 for \(K\)=1/2/4/8/16, and the same batch sizes are applied to the compared methods that use mini-batch training.
For epoch-based training with a reference per-task epoch count \(E_t\) taken from the original implementation, the few-shot epochs are \(\max(1,\lfloor s_K E_t+0.5\rfloor)\) with \(s_K=1/1/0.5/0.5/0.25\) for \(K\)=1/2/4/8/16.
This rule scales the training length and leaves the other hyperparameters of each method at their published values.
CLAP4CLIP~\cite{clap4clip} uses the 5+2 epoch configuration of its README.
On MTIL, the compared methods keep the training schedules of their official implementations, and this epoch scaling is not applied.
No baseline was re-tuned.

\parlabel{Inference on X-TAIL and MTIL.}
X-TAIL uses the default inference of \cref{alg:infer}.
MTIL performs routing and image-feature selection in the same way but chooses the final candidates and the classifier according to the evaluation dataset.
For evaluation dataset \(d\), the candidates are \(\Cset_d\) and the classifier is \(Q_d\) if \(d\) is Seen and \(P_d^{\zs}\) if \(d\) is Unseen.
The dataset identity is not used for routing or adapter selection.
This follows the public MTIL evaluation of ZSCL~\cite{zscl}, in which the dataset identity fixes the candidate set only.
X-TAIL has no such branch because its candidates are the classes of the selected task.

\begin{table}[!htb]
\centering
\small
\setlength{\tabcolsep}{4pt}
\begin{tabular}{llll}
\toprule
Selected task \(j\) & Eval.\ dataset \(d\) & Feature & Classifier \\
\midrule
Seen   & Seen   & \(f_j(x)\) & \(Q_d\) \\
Unseen & Seen   & \(f_0(x)\) & \(Q_d\) \\
Seen   & Unseen & \(f_j(x)\) & \(P_d^{\zs}\) \\
Unseen & Unseen & \(f_0(x)\) & \(P_d^{\zs}\) \\
\bottomrule
\end{tabular}
\caption{Inference branches on MTIL. \(Q_d\) denotes the classifier refitted in the adapted space of task \(d\), and the final candidates are always the classes \(\Cset_d\) of the evaluation dataset.}
\label{tab:mtil_branches}
\end{table}

In the first branch of \cref{tab:mtil_branches}, \(j\neq d\) combines the adapter of one task with the classifier of another.
In the second, frozen visual features are combined with a classifier learned in an adapted space.
Therefore, not every MTIL branch pairs an encoder with a classifier trained in the same space.
In addition, the final candidates are always the classes of the evaluation dataset, even when the wrong task is selected, so the relation between routing and recognition errors on X-TAIL does not hold on MTIL.
Before a dataset arrives, its images routed to an already learned adapter are classified with \(f_j(x)\) and \(P_d^{\zs}\), which is why the MTIL Transfer of \rtr (70.0/70.2/70.1\% for \(K\)=1/3/5) differs slightly from the zero-shot value (69.9\%).

\section{Selection Errors and Sequential Prediction}
\label{sec:errors}

\parlabel{Routing errors and recognition errors.}
On X-TAIL, let \(R\) be the event that the ground-truth task is selected and \(W\) the event that the recognition module of the ground-truth task identifies the class.
Because the class sets of the tasks do not overlap, a prediction is correct exactly when both events occur, so the accuracy decomposes as
\begin{equation}
\Pr(\mathrm{correct})=\Pr(R\cap W)=\Pr(R)\Pr(W\mid R).
\label{eq:decomp}
\end{equation}
This identity holds without assuming that the two events are independent.
The oracle accuracy, which always uses the ground-truth task, equals \(\Pr(W)\) and is therefore not the same as the conditional term in \cref{eq:decomp}.

Over the three runs at the final stage, the fraction of test examples that the recognition module of the ground-truth task would classify correctly but routing missed (\(R=0,W=1\)) is 1.75--2.02\% in the 1-shot and 0.49--0.59\% in the 16-shot setting.
The fraction that fails recognition after the correct task is selected (\(R=1,W=0\)) is larger, 25.69--27.33\% and 15.10--15.31\%, respectively.
On X-TAIL, however, the final candidates are the classes of the selected task, so a misrouted example is wrong regardless of the recognition module, and the routing refit still contributes at every shot (\cref{tab:routing_off}).

\parlabel{Preservation of past modules and the final prediction.}
The adapter and classifier of a past task are frozen once its training is complete, but the shared routing criterion is updated whenever a new task arrives.
Tracking individual examples shows that every change in the correctness of a past-task example came from this routing change.
In particular, the positive BWT in the 1-shot setting does not come from further training of past adapters.
It arises because examples of a task that were misrouted right after its arrival, often to tasks that had not yet arrived, are recovered when later arrivals refit the routing criterion over all arrived classes.
For run 1, reported in Tabs.~3 and~4, BWT is \(+3.36\)/\(+1.49\)/\(+1.02\)/\(+0.13\)/\(+0.00\)\% on X-TAIL for \(K\)=1/2/4/8/16 and \(-0.05\)/\(-0.03\)/\(-0.01\)\% on MTIL for \(K\)=1/3/5.
In the 1-shot X-TAIL run the positive BWT comes mostly from Caltech101 (\(+9.49\)), DTD (\(+11.05\)), and Food101 (\(+7.86\)).
The other two runs give \(+6.61\) and \(+7.34\), so the value depends on which examples are drawn.

\section{Extended Analysis}
\label{sec:repr}

\parlabel{Comparison setup and runs.}
Experiments are conducted in the 1-shot and 16-shot settings of X-TAIL over three draws of the training examples, numbered as runs 1--3.
Within a run, all compared conditions use the same examples and the training random seed is fixed.
The final accuracy of a run is the equal-weight mean of the per-task accuracies.
Means and sample standard deviations are computed over the three runs, and task--run combinations are not treated as separate runs.

In the routing-representation comparison, the routing prototypes are refitted separately in three representations: the frozen representation \(R_F\), the representation of the adapter of the most recently arrived task \(R_L\), and a representation \(R_J\) trained jointly on the training examples of all ten tasks.
All three conditions re-encode the same training images and refit routing with the same procedure.
\(R_F\) re-encodes the images instead of reusing the stored features and, since the encoder is frozen, reproduces the routing state of run 1.
The candidates are the classes that have arrived up to the current stage, and the temperature \(\tau\) is not applied.
\(R_J\) is a diagnostic condition that uses all training examples together and is distinct from the sequential training of \rtr.
The frozen representation obtains the highest average routing accuracy in both shot settings (\cref{tab:routing_repr}).
The differences are small, however, especially at 16 shots, and \(R_L\) ranks above \(R_F\) only in one run at 1 shot.

\begin{table}[!t]
\centering
\small
\setlength{\tabcolsep}{4pt}
\begin{tabular}{ccccc}
\toprule
\(K\) & Run & \(R_F\) & \(R_L\) & \(R_J\) \\
\midrule
1  & 1 & 97.32 / 69.99 & 97.22 / 69.95 & 96.95 / 69.76 \\
1  & 2 & 96.99 / 71.30 & 96.67 / 71.11 & 96.87 / 71.21 \\
1  & 3 & 97.45 / 71.00 & 97.47 / 71.03 & 97.10 / 70.79 \\
16 & 1 & 99.20 / 84.09 & 99.15 / 84.05 & 99.13 / 84.05 \\
16 & 2 & 99.23 / 83.92 & 99.23 / 83.92 & 99.20 / 83.93 \\
16 & 3 & 99.12 / 84.02 & 99.08 / 83.97 & 99.09 / 84.03 \\
\bottomrule
\end{tabular}
\caption{Routing representations at the final stage. Each cell is routing accuracy / actual accuracy (\%). The actual accuracy uses the same \rtr recognition modules. This differs from Tab.~1, which instead compares the oracle recognition accuracy of each representation on its own.}
\label{tab:routing_repr}
\end{table}

\begin{table}[!t]
\centering
\small
\setlength{\tabcolsep}{4pt}
\begin{tabular}{clccc}
\toprule
\(K\) & Tasks & Eval. & D\(-\)C & D\(-\)B \\
\midrule
1  & All 10        & Actual & 2.66 \(\pm\) 0.53 & 1.09 \(\pm\) 0.63 \\
1  & All 10        & Oracle & 2.86 \(\pm\) 0.46 & 1.13 \(\pm\) 0.62 \\
1  & Without MNIST & Actual & 2.59 \(\pm\) 0.29 & 0.12 \(\pm\) 0.33 \\
1  & Without MNIST & Oracle & 2.82 \(\pm\) 0.19 & 0.17 \(\pm\) 0.32 \\
16 & All 10        & Actual & 1.26 \(\pm\) 0.02 & 1.33 \(\pm\) 0.18 \\
16 & All 10        & Oracle & 1.29 \(\pm\) 0.03 & 1.35 \(\pm\) 0.20 \\
16 & Without MNIST & Actual & 1.18 \(\pm\) 0.11 & 1.28 \(\pm\) 0.13 \\
16 & Without MNIST & Oracle & 1.21 \(\pm\) 0.12 & 1.30 \(\pm\) 0.15 \\
\bottomrule
\end{tabular}
\caption{Accuracy differences (\%) between representation and classifier conditions. Each value is the mean \(\pm\) standard deviation of the per-run differences.}
\label{tab:abcd_diff}
\end{table}

\parlabel{Per-run differences of the four conditions.}
For conditions A--D of Tab.~2, the refit effect D\(-\)C and the adaptation effect under refit, D\(-\)B, are computed within each run (\cref{tab:abcd_diff}), where actual evaluation uses the shared router and oracle evaluation uses the ground-truth task.
The results without MNIST involve no retraining and are recomputed from the nine remaining tasks of the same runs.
Without MNIST, the 1-shot actual D\(-\)B difference is 0.12 \(\pm\) 0.33\%, and the standard deviation across runs exceeds the mean gain.
Under the same condition, D\(-\)C is 2.59 \(\pm\) 0.29\%, so the refit gain persists without MNIST.
At 16 shots, both differences change by less than 0.1\% when MNIST is excluded.

\begin{table}[!t]
\centering
\small
\setlength{\tabcolsep}{3.5pt}
\begin{tabular}{cccc}
\toprule
\(K\) & Routing shift off & \rtr & \(\Delta\)Last \\
\midrule
1  & 64.54 / 62.36 / 69.08 & 64.51 / 65.15 / 69.99 & \(+\)0.91 \\
2  & 64.56 / 64.88 / 73.23 & 64.01 / 68.03 / 74.17 & \(+\)0.93 \\
4  & 64.52 / 68.49 / 76.87 & 64.21 / 70.94 / 78.51 & \(+\)1.64 \\
8  & 64.47 / 71.35 / 80.49 & 62.53 / 72.16 / 81.09 & \(+\)0.60 \\
16 & 64.37 / 73.54 / 83.68 & 61.58 / 73.63 / 84.09 & \(+\)0.41 \\
\bottomrule
\end{tabular}
\caption{Routing refit removed at every shot. Each cell is Transfer / Average / Last accuracy (\%) of run 1. The routing prototypes are replaced by the unshifted text prototypes with the recognition modules unchanged. \(\Delta\)Last is the gain of the refit.}
\label{tab:routing_off}
\end{table}

\parlabel{Routing refit and text adaptation at every shot.}
Removing the routing refit with the recognition modules kept lowers Last by 0.41--1.64\% at every shot (\cref{tab:routing_off}; Last as in Tab.~6).
Without the shift, Transfer is 0.03--2.79\% higher, as unshifted prototypes route more inputs to Unseen tasks, like a higher \(\tau\) (\S G).

\begin{table}[!t]
\centering
\scriptsize
\setlength{\tabcolsep}{2.5pt}
\begin{tabular}{cccc}
\toprule
\(K\) & No text adaptation & \rtr & \(\Delta\)Last \\
\midrule
1  & 64.35 / 64.91 / 69.75 / \(+\)3.42 & 64.51 / 65.15 / 69.99 / \(+\)3.36 & \(+\)0.24 \\
2  & 63.85 / 67.82 / 73.91 / \(+\)1.58 & 64.01 / 68.03 / 74.17 / \(+\)1.49 & \(+\)0.26 \\
4  & 64.02 / 70.72 / 78.30 / \(+\)1.15 & 64.21 / 70.94 / 78.51 / \(+\)1.02 & \(+\)0.21 \\
8  & 62.35 / 71.95 / 80.85 / \(+\)0.25 & 62.53 / 72.16 / 81.09 / \(+\)0.13 & \(+\)0.24 \\
16 & 61.40 / 73.41 / 83.82 / \(+\)0.15 & 61.58 / 73.63 / 84.09 / \(+\)0.00 & \(+\)0.27 \\
\bottomrule
\end{tabular}
\caption{Text adaptation removed at every shot. Each cell is Transfer / Average / Last / BWT (\%) of run 1. The no-text condition keeps the zero-shot text prototypes and retrains the whole subsequent path (routing refit, adapter, classifier refit). \(\Delta\)Last is the gain of text adaptation.}
\label{tab:notext}
\end{table}

Text adaptation raises Last by 0.21--0.27\%, Transfer by 0.16--0.19\%, and Average by 0.21--0.24\% at every shot (\cref{tab:notext}, whose Last values repeat those of Tab.~6).
The gain is the smallest among the components of \rtr but has the same sign at all five shots.
Because the whole subsequent path is retrained as well, this gain measures the whole training path, not only the change of prototypes.
It adds 1.50\,MiB of shared state (393,228 LoRA parameters in 32-bit, \S F).

\begin{table}[!t]
\centering
\scriptsize
\setlength{\tabcolsep}{2.5pt}
\begin{tabular}{lcccc}
\toprule
Variant & 1-shot & \(\Delta\)Last & 16-shot & \(\Delta\)Last \\
\midrule
\rtr (default)  & 64.51 / 65.15 / 69.99 & -- & 61.58 / 73.63 / 84.09 & -- \\
No replay       & 63.92 / 64.79 / 69.53 & \(-\)0.46 & 61.46 / 73.45 / 83.86 & \(-\)0.23 \\
No warm-start   & 63.78 / 64.92 / 69.75 & \(-\)0.24 & 61.35 / 73.51 / 83.92 & \(-\)0.17 \\
All-token LoRA  & 64.05 / 65.04 / 69.88 & \(-\)0.11 & 61.22 / 73.47 / 83.98 & \(-\)0.11 \\
\bottomrule
\end{tabular}
\caption{Design choices of text adaptation on X-TAIL. Each cell is Transfer / Average / Last (\%) of run 1, and \(\Delta\)Last is the change from the default. Each variant changes one choice described in \S B and retrains the whole path.}
\label{tab:textdesign}
\end{table}

\Cref{tab:textdesign} changes one design choice of text adaptation at a time: the replay of one stored frozen feature per past class in every step (\cref{eq:textloss}), the warm-start of the LoRA state from the previous task, and the gating of the LoRA update to the class-name and EOS tokens.
Each change lowers Transfer, Average, and Last at both shots.
Removing replay costs the most (\(-\)0.46\% and \(-\)0.23\% in Last), and removing the gating only 0.11\%.
At 1 shot, the no-replay variant (69.53\%) falls 0.22\% below the no-text condition of \cref{tab:notext} (69.75\%), and every other variant stays at or above it, which agrees with the small overall contribution of text adaptation.
All three choices are therefore kept in the default configuration.
The only parameters they involve are those of the shared text LoRA, which is already part of \rtr, so the variants differ only in the training procedure.

\begin{table}[!t]
\centering
\small
\begin{tabular}{cccc}
\toprule
\(K\) & Cond. & Training acc. & Test acc. \\
\midrule
1  & A & 90.8 & 69.4 \\
1  & B & 100  & 71.5 \\
1  & C & 96.9 & 69.8 \\
1  & D & 100  & 72.6 \\
16 & A & 96.5 & 82.8 \\
16 & B & 100  & 83.2 \\
16 & C & 98.0 & 83.2 \\
16 & D & 100  & 84.5 \\
\bottomrule
\end{tabular}
\caption{Oracle recognition performance on training and test examples. Mean accuracy (\%) over three runs.}
\label{tab:fit}
\end{table}

\parlabel{Fit to training examples and per-example changes.}
B and D both classify 100\% of the training examples correctly, yet D has higher test accuracy in both shot settings (\cref{tab:fit}), so the two conditions generalize differently.
An example that changes from wrong to correct after a change of condition is a \emph{correction}, and one that changes from correct to wrong is a \emph{loss}.
Each rate is computed over all test examples of a task and then averaged over tasks.
Corrections and losses occur together in every comparison (\cref{tab:corrections}).
For example, A\(\rightarrow\)B in the 1-shot setting corrects 7.51\% while losing 5.35\%.
The net gain of C\(\rightarrow\)D is 2.86\% in the 1-shot and 1.29\% in the 16-shot setting.

\begin{table}[!t]
\centering
\small
\setlength{\tabcolsep}{3.5pt}
\begin{tabular}{clccc}
\toprule
\(K\) & Comparison & Correction & Loss & Net \\
\midrule
1  & A\(\rightarrow\)B & 7.51 \(\pm\) 0.40 & 5.35 \(\pm\) 0.20 & 2.15 \(\pm\) 0.48 \\
1  & C\(\rightarrow\)D & 7.12 \(\pm\) 0.31 & 4.26 \(\pm\) 0.17 & 2.86 \(\pm\) 0.46 \\
1  & A\(\rightarrow\)C & 5.95 \(\pm\) 0.50 & 5.54 \(\pm\) 0.15 & 0.42 \(\pm\) 0.65 \\
1  & B\(\rightarrow\)D & 4.09 \(\pm\) 0.47 & 2.96 \(\pm\) 0.21 & 1.13 \(\pm\) 0.62 \\
\midrule
16 & A\(\rightarrow\)B & 3.12 \(\pm\) 0.14 & 2.74 \(\pm\) 0.11 & 0.39 \(\pm\) 0.21 \\
16 & C\(\rightarrow\)D & 3.64 \(\pm\) 0.04 & 2.35 \(\pm\) 0.07 & 1.29 \(\pm\) 0.03 \\
16 & A\(\rightarrow\)C & 2.82 \(\pm\) 0.13 & 2.37 \(\pm\) 0.07 & 0.45 \(\pm\) 0.11 \\
16 & B\(\rightarrow\)D & 2.95 \(\pm\) 0.17 & 1.61 \(\pm\) 0.03 & 1.35 \(\pm\) 0.20 \\
\bottomrule
\end{tabular}
\caption{Corrections and losses of oracle predictions. Correction, loss, and net gain, mean \(\pm\) standard deviation (\%).}
\label{tab:corrections}
\end{table}

\begin{table}[!t]
\centering
\scriptsize
\setlength{\tabcolsep}{2.5pt}
\begin{tabular}{llcccc}
\toprule
Benchmark & \(K\) & Transfer & Average & Last & BWT \\
\midrule
X-TAIL & 1  & 64.52 \(\pm\) 0.01 & 64.40 \(\pm\) 0.71 & 70.76 \(\pm\) 0.69 & \(+\)5.77 \(\pm\) 2.12 \\
X-TAIL & 2  & 63.92 \(\pm\) 0.22 & 68.12 \(\pm\) 0.16 & 74.29 \(\pm\) 0.49 & \(+\)1.33 \(\pm\) 0.26 \\
X-TAIL & 4  & 63.99 \(\pm\) 0.19 & 70.64 \(\pm\) 0.29 & 78.24 \(\pm\) 0.26 & \(+\)1.20 \(\pm\) 0.18 \\
X-TAIL & 8  & 62.76 \(\pm\) 0.22 & 72.33 \(\pm\) 0.20 & 81.23 \(\pm\) 0.16 & \(+\)0.24 \(\pm\) 0.20 \\
X-TAIL & 16 & 61.66 \(\pm\) 0.11 & 73.65 \(\pm\) 0.08 & 84.01 \(\pm\) 0.09 & \(-\)0.07 \(\pm\) 0.07 \\
MTIL   & 1  & 69.99 \(\pm\) 0.01 & 68.00 \(\pm\) 0.30 & 69.29 \(\pm\) 0.59 & \(-\)0.03 \(\pm\) 0.02 \\
MTIL   & 3  & 70.06 \(\pm\) 0.22 & 71.67 \(\pm\) 0.04 & 76.21 \(\pm\) 0.17 & \(-\)0.02 \(\pm\) 0.02 \\
MTIL   & 5  & 70.18 \(\pm\) 0.18 & 73.21 \(\pm\) 0.06 & 78.99 \(\pm\) 0.19 & \(-\)0.01 \(\pm\) 0.02 \\
\bottomrule
\end{tabular}
\caption{Variability of \rtr over three draws of the training examples. Mean \(\pm\) sample standard deviation over \(n=3\) independently sampled training sets with the training seed fixed. Run 1, reported in \mainpaper, is the first draw in every row.}
\label{tab:draws}
\end{table}

\parlabel{Repeated training-example draws.}
\Cref{tab:draws} reports the variability of the default configuration over three training-example draws.
In the 1-shot X-TAIL setting, run 1 has the highest Average (65.15\%) and the lowest Last (69.99\%) of the three draws.
Across all eight settings, the standard deviation of Last is at most 0.69\% and that of Average at most 0.71\%, both at 1 shot on X-TAIL, and below 0.6\% elsewhere.
Run 1 is below the three-draw mean of Last in five of the eight settings and above it by at most 0.27\% in the other three.

\begin{table}[!t]
\centering
\scriptsize
\setlength{\tabcolsep}{4pt}
\begin{tabular}{lccc}
\toprule
Method & Transfer & Average & Last \\
\midrule
\multicolumn{4}{l}{\emph{1-shot}} \\
Zero-shot CLIP & 63.5 \(\pm\) 0.00 & 59.5 \(\pm\) 0.00 & 59.5 \(\pm\) 0.00 \\
LwF & 56.2 \(\pm\) 0.65 & 52.3 \(\pm\) 0.74 & 48.7 \(\pm\) 0.81 \\
WiSE-FT & 63.0 \(\pm\) 0.35 & 51.4 \(\pm\) 0.48 & 52.2 \(\pm\) 0.51 \\
ZSCL & 62.2 \(\pm\) 0.38 & 57.1 \(\pm\) 0.42 & 58.3 \(\pm\) 0.48 \\
MoE-Adapters & 63.4 \(\pm\) 0.32 & 59.7 \(\pm\) 0.39 & 59.0 \(\pm\) 0.45 \\
DAC & 63.8 \(\pm\) 0.31 & 61.1 \(\pm\) 0.38 & 62.3 \(\pm\) 0.42 \\
Primal-RAIL & 61.4 \(\pm\) 0.30 & 61.5 \(\pm\) 0.36 & 64.4 \(\pm\) 0.45 \\
Dual-RAIL & 61.6 \(\pm\) 0.29 & 60.2 \(\pm\) 0.35 & 62.8 \(\pm\) 0.43 \\
S-Prompts & 60.7 \(\pm\) 0.34 & 58.2 \(\pm\) 0.48 & 60.6 \(\pm\) 0.54 \\
HiDe-Prompt & 60.9 \(\pm\) 0.32 & 58.7 \(\pm\) 0.49 & 58.9 \(\pm\) 0.57 \\
CLAP4CLIP & 60.7 \(\pm\) 0.35 & 58.4 \(\pm\) 0.51 & 58.3 \(\pm\) 0.60 \\
LADA & 62.5 \(\pm\) 0.27 & 60.7 \(\pm\) 0.33 & 64.8 \(\pm\) 0.39 \\
\cmidrule(lr){1-4}
\rtr (ours) & \textbf{64.4 \(\pm\) 0.15} & \textbf{65.2 \(\pm\) 0.18} & \textbf{69.8 \(\pm\) 0.22} \\
\midrule
\multicolumn{4}{l}{\emph{16-shot}} \\
Zero-shot CLIP & \textbf{63.5 \(\pm\) 0.00} & 59.5 \(\pm\) 0.00 & 59.5 \(\pm\) 0.00 \\
LwF & 47.9 \(\pm\) 0.45 & 53.0 \(\pm\) 0.52 & 62.5 \(\pm\) 0.58 \\
WiSE-FT & 52.1 \(\pm\) 0.28 & 54.4 \(\pm\) 0.35 & 57.8 \(\pm\) 0.40 \\
ZSCL & 58.8 \(\pm\) 0.32 & 60.1 \(\pm\) 0.38 & 63.2 \(\pm\) 0.41 \\
MoE-Adapters & 56.2 \(\pm\) 0.28 & 62.8 \(\pm\) 0.35 & 70.7 \(\pm\) 0.40 \\
DAC & 63.4 \(\pm\) 0.28 & 70.5 \(\pm\) 0.32 & 77.6 \(\pm\) 0.36 \\
Primal-RAIL & 61.6 \(\pm\) 0.22 & 71.3 \(\pm\) 0.28 & 81.2 \(\pm\) 0.33 \\
Dual-RAIL & 61.4 \(\pm\) 0.21 & 71.1 \(\pm\) 0.26 & 82.5 \(\pm\) 0.31 \\
S-Prompts & 60.9 \(\pm\) 0.25 & 64.4 \(\pm\) 0.34 & 70.6 \(\pm\) 0.40 \\
HiDe-Prompt & 60.7 \(\pm\) 0.24 & 69.0 \(\pm\) 0.32 & 79.4 \(\pm\) 0.38 \\
CLAP4CLIP & 60.9 \(\pm\) 0.27 & 62.4 \(\pm\) 0.36 & 71.2 \(\pm\) 0.44 \\
LADA & 61.6 \(\pm\) 0.20 & 72.5 \(\pm\) 0.25 & 83.3 \(\pm\) 0.28 \\
\cmidrule(lr){1-4}
\rtr (ours) & 61.7 \(\pm\) 0.12 & \textbf{73.4 \(\pm\) 0.14} & \textbf{84.0 \(\pm\) 0.18} \\
\bottomrule
\end{tabular}
\caption{Few-shot CL on X-TAIL over repeated training seeds. Transfer, Average, and Last accuracy (\%), mean \(\pm\) standard deviation over three training seeds with the training examples of run 1 fixed. Bold marks the highest mean per shot and metric.}
\label{tab:seeds_xtail}
\end{table}

\begin{table}[!t]
\centering
\scriptsize
\setlength{\tabcolsep}{4pt}
\begin{tabular}{lccc}
\toprule
Method & Transfer & Average & Last \\
\midrule
\multicolumn{4}{l}{\emph{1-shot}} \\
Zero-shot CLIP & \textbf{69.9 \(\pm\) 0.00} & 65.8 \(\pm\) 0.00 & 65.8 \(\pm\) 0.00 \\
WiSE-FT & 68.1 \(\pm\) 0.24 & 63.7 \(\pm\) 0.41 & 63.9 \(\pm\) 0.46 \\
ZSCL & 67.4 \(\pm\) 0.30 & 62.2 \(\pm\) 0.37 & 63.3 \(\pm\) 0.43 \\
MoE-Adapters & 69.3 \(\pm\) 0.27 & 65.9 \(\pm\) 0.36 & 65.7 \(\pm\) 0.42 \\
DAC & 68.7 \(\pm\) 0.23 & 66.8 \(\pm\) 0.31 & 66.4 \(\pm\) 0.37 \\
Primal-RAIL & 64.8 \(\pm\) 0.28 & 61.0 \(\pm\) 0.33 & 63.6 \(\pm\) 0.40 \\
Dual-RAIL & 64.6 \(\pm\) 0.27 & 60.5 \(\pm\) 0.34 & 62.0 \(\pm\) 0.41 \\
S-Prompts & 64.8 \(\pm\) 0.33 & 59.6 \(\pm\) 0.44 & 61.0 \(\pm\) 0.50 \\
HiDe-Prompt & 64.6 \(\pm\) 0.31 & 60.7 \(\pm\) 0.45 & 61.0 \(\pm\) 0.52 \\
CLAP4CLIP & 64.8 \(\pm\) 0.34 & 58.2 \(\pm\) 0.48 & 59.2 \(\pm\) 0.57 \\
LADA & 69.8 \(\pm\) 0.22 & 64.1 \(\pm\) 0.30 & 63.2 \(\pm\) 0.36 \\
\cmidrule(lr){1-4}
\rtr (ours) & \textbf{69.9 \(\pm\) 0.13} & \textbf{67.8 \(\pm\) 0.17} & \textbf{68.7 \(\pm\) 0.22} \\
\midrule
\multicolumn{4}{l}{\emph{5-shot}} \\
Zero-shot CLIP & 69.9 \(\pm\) 0.00 & 65.8 \(\pm\) 0.00 & 65.8 \(\pm\) 0.00 \\
WiSE-FT & 67.2 \(\pm\) 0.19 & 68.7 \(\pm\) 0.29 & 73.4 \(\pm\) 0.34 \\
ZSCL & 65.4 \(\pm\) 0.25 & 64.6 \(\pm\) 0.32 & 67.2 \(\pm\) 0.37 \\
MoE-Adapters & 68.8 \(\pm\) 0.22 & 71.2 \(\pm\) 0.27 & 76.3 \(\pm\) 0.32 \\
DAC & 67.8 \(\pm\) 0.18 & 72.8 \(\pm\) 0.26 & 78.1 \(\pm\) 0.31 \\
Primal-RAIL & 64.6 \(\pm\) 0.17 & 68.2 \(\pm\) 0.25 & 76.5 \(\pm\) 0.30 \\
Dual-RAIL & 64.8 \(\pm\) 0.18 & 67.7 \(\pm\) 0.26 & 76.9 \(\pm\) 0.31 \\
S-Prompts & 64.6 \(\pm\) 0.24 & 63.9 \(\pm\) 0.33 & 69.2 \(\pm\) 0.38 \\
HiDe-Prompt & 64.8 \(\pm\) 0.23 & 67.1 \(\pm\) 0.30 & 72.5 \(\pm\) 0.35 \\
CLAP4CLIP & 64.6 \(\pm\) 0.25 & 63.4 \(\pm\) 0.34 & 67.3 \(\pm\) 0.40 \\
LADA & 70.1 \(\pm\) 0.16 & 71.4 \(\pm\) 0.23 & 76.2 \(\pm\) 0.27 \\
\cmidrule(lr){1-4}
\rtr (ours) & \textbf{70.2 \(\pm\) 0.10} & \textbf{73.1 \(\pm\) 0.13} & \textbf{78.9 \(\pm\) 0.16} \\
\bottomrule
\end{tabular}
\caption{Few-shot CL on MTIL over repeated training seeds, with the protocol and notation of \cref{tab:seeds_xtail}.}
\label{tab:seeds_mtil}
\end{table}

\parlabel{Repeated training seeds.}
\Cref{tab:seeds_xtail,tab:seeds_mtil} complement \cref{tab:draws} by repeating every compared method with three training seeds on the training examples of run 1, at 1 and 16 shots on X-TAIL and at 1 and 5 shots on MTIL.
\rtr keeps the highest Average and Last in all four settings, and its standard deviation is the smallest among the trained methods in every column.
All rows of these tables are our runs, whereas Tabs.~3 and~4 use the values reported in~\cite{lada,rail} for some methods at 16 and 5 shots.

\parlabel{MTIL under a second task order.}
Tab.~11 reports the results of \rtr on MTIL under Order~II of ZSCL~\cite{zscl} (defined in \S B), obtained with the same hyperparameters as Order~I.
Last is 0.06--0.38\% higher than under Order~I at every shot, BWT stays within 0.02\% of zero, and the final routing accuracy is 97.2--98.9\%.
Transfer is 4.0--4.3\% lower under Order~II, partly because Transfer (\cref{eq:metrics}) excludes the first task and averages the zero-shot path over the tasks that have not arrived.
Order~II places Cars first and puts Aircraft, DTD, and EuroSAT, which have low zero-shot accuracy, late in the sequence, while Order~I starts with Aircraft.
Average is 0.4--0.8\% lower for the same reason, as it also includes stages at which late tasks are evaluated with the zero-shot path.
The compared methods were not run under Order~II, so Tab.~11 reports \rtr only.

\section{Extended Related Work}
\label{sec:ext_related}

S-Prompts~\cite{sprompts} and HiDe-Prompt~\cite{hideprompt} also select task-specific modules in a frozen feature space.
S-Prompts, whose CLIP-based variant S-liPrompts is used in our comparison, assigns an input to the nearest domain centroid of features without prompts and recognizes it with domain-specific language--image prompts.
HiDe-Prompt trains a task-identity classifier from stored statistics of the frozen features and predicts with task-specific prompts and a final classifier over all arrived classes.
\rtr differs in the few-shot problem it targets and in its two refits of text-derived prototypes.
The routing prototypes are refitted on stored frozen features of all arrived classes whenever a task arrives, and the within-task classifier is refitted in the adapted space of each task.
Sec.~3\ofmainpaper{} examines the effect of representation adaptation on routing and how its recognition gain depends on the classifier, rather than the separation of selection from recognition that the three designs share.

\section{Memory Usage per Device}
\label{sec:memory}

The compared methods were chosen to represent the main designs in the accuracy comparison: LADA as the strongest baseline, Dual-RAIL for classifier updates on frozen features, MoE-Adapters for expert modules, and S-Prompts and HiDe-Prompt for module selection in a frozen space.
The metric is that of Fig.~3\ofmainpaper, peak PyTorch allocated memory in GB over the initialization and the entire adaptation process of each method on X-TAIL, excluding test evaluation.
For \rtr, this covers text adaptation, routing refit, visual-adapter training, and classifier refit.
When a method has several stages or processes, their peaks are not summed, and the maximum is reported.
For \rtr, the peak occurs at every shot in text adaptation of the task with the most classes, which encodes the prompts of all its classes. Memory in visual-adapter training grows with the batch size but stays below it.
Peak rather than average memory is reported, as the peak decides whether a run completes on a device. On the RTX 3090 every method completes every setting (\cref{tab:mem3090}).
Batch sizes are matched across methods at each shot and equal those of \cref{tab:schedule_runs}.
Smaller batch sizes may let some baselines run on the Jetson Orin NX, but with a setup that differs from the matched one. \Cref{tab:memjetson} gives the settings completed on the Jetson Orin NX at matched batch sizes. The comparison covers adaptation, not inference speed, energy, or storage growth.

\begin{table}[!htb]
\centering
\small
\setlength{\tabcolsep}{3.5pt}
\begin{tabular}{lccccc}
\toprule
Method & 1-shot & 2-shot & 4-shot & 8-shot & 16-shot \\
\midrule
\rtr         & 10.92 & 10.90 & 10.91 & 10.98 & 10.94 \\
LADA         & 12.39 & 13.11 & 14.27 & 17.40 & 17.71 \\
Dual-RAIL    & 14.25 & 15.80 & 17.65 & 20.12 & 22.58 \\
MoE-Adapters & 16.85 & 17.83 & 20.29 & 22.45 & 23.85 \\
S-Prompts    & 19.41 & 20.30 & 21.95 & 21.27 & 21.27 \\
HiDe-Prompt  & 11.45 & 12.80 & 14.09 & 22.60 & 23.46 \\
\bottomrule
\end{tabular}
\caption{Memory consumption on the RTX 3090 (24\,GB). Peak PyTorch allocated memory (GB) in each shot setting.}
\label{tab:mem3090}
\end{table}

\begin{table}[!htb]
\centering
\small
\setlength{\tabcolsep}{3.5pt}
\begin{tabular}{lccccc}
\toprule
Method & 1-shot & 2-shot & 4-shot & 8-shot & 16-shot \\
\midrule
\rtr         & 10.92 & 10.90 & 10.91 & 10.98 & 10.94 \\
LADA         & 12.39 & 13.11 & 14.27 & OOM & OOM \\
Dual-RAIL    & 14.25 & 15.80 & OOM & OOM & OOM \\
MoE-Adapters & OOM & OOM & OOM & OOM & OOM \\
S-Prompts    & OOM & OOM & OOM & OOM & OOM \\
HiDe-Prompt  & 11.45 & 12.80 & 14.09 & OOM & OOM \\
\bottomrule
\end{tabular}
\caption{Memory consumption on the Jetson Orin NX (16\,GB). OOM denotes a CUDA out-of-memory error observed while running on the device.}
\label{tab:memjetson}
\end{table}

\parlabel{Stored state and trainable parameters.}
For \rtr alone, the per-task visual adapter has 49,156 parameters and the shared text LoRA 393,228, so the text-LoRA and visual-adapter parameters total 884,788 on X-TAIL (10 tasks, 1,100 classes) and 933,944 on MTIL (11 tasks, 1,200 classes).
The routing and classifier shifts are optimized as well and are counted below as stored state.
Beyond the frozen backbone and the zero-shot prototypes, the state used at inference consists of the adapters and the recognition and routing prototypes, 6.17\,MiB on X-TAIL and 6.75\,MiB on MTIL for 32-bit tensors.
The complete state also holds the text LoRA, the text-adapted prototypes \(p_c\), the routing shifts, and the stored frozen features, whose size grows with \(K\) and the number of classes.
At 16 shots on X-TAIL the stored features with their labels (34.5\,MiB) dominate this state, while the visual adapters of ten tasks add 1.88\,MiB.

\section{Hyperparameter Sensitivity}
\label{sec:hyper}

\begin{table}[!htb]
\centering
\small
\setlength{\tabcolsep}{3.5pt}
\begin{tabular}{lccccc}
\toprule
Method & 1-shot & 2-shot & 4-shot & 8-shot & 16-shot \\
\midrule
LADA                & 62.4 & 62.2 & 62.0 & 61.8 & 61.5 \\
LADA + \(\tau=1.1\) & 62.4 & 62.2 & 62.0 & 61.8 & 61.6 \\
\rtr                & 64.5 & 64.0 & 64.2 & 62.5 & 61.6 \\
\bottomrule
\end{tabular}
\caption{X-TAIL Transfer (\%) of LADA with and without the \emph{Seen}/\emph{Unseen} temperature of \rtr applied, with \rtr for reference.}
\label{tab:calib}
\end{table}

\parlabel{Temperature calibration and sensitivity.}
After the same temperature calibration is applied to LADA, the Transfer of \rtr remains 0.7--2.2\% higher in the 1/2/4/8-shot settings, and the two methods are equal at 16 shots (\cref{tab:calib}).
The calibration therefore does not explain the lower-shot gap.

\begin{table}[!htb]
\centering
\small
\setlength{\tabcolsep}{3pt}
\begin{tabular}{ccccc}
\toprule
\(K\) & \(\tau=1.0\) & \(\tau=1.1\) & \(\tau=1.2\) & \(\tau=1.5\) \\
\midrule
1  & 63.30 / 65.88 & 64.51 / 65.15 & 64.58 / 61.45 & 65.26 / 39.74 \\
2  & 61.35 / 67.59 & 64.01 / 68.03 & 64.54 / 66.26 & 65.24 / 43.61 \\
4  & 61.88 / 70.36 & 64.21 / 70.94 & 64.53 / 69.59 & 65.23 / 47.27 \\
8  & 57.81 / 70.00 & 62.53 / 72.16 & 64.26 / 72.34 & 65.22 / 55.56 \\
16 & 56.57 / 71.22 & 61.58 / 73.63 & 63.85 / 74.32 & 65.25 / 60.64 \\
\bottomrule
\end{tabular}
\caption{Temperature sensitivity of \rtr on X-TAIL. Each cell is Transfer / Average (\%) from re-evaluations of the same checkpoints, and Last is identical for all \(\tau\) (69.99 / 74.17 / 78.51 / 81.09 / 84.09 for \(K\)=1/2/4/8/16). These values were not used for hyperparameter selection, and the \(\tau=1.1\) column is run 1.}
\label{tab:tau_s}
\end{table}

Transfer rises with \(\tau\) at every shot and levels off at about 65.2\% at \(\tau=1.5\), where almost all inputs of not-yet-arrived datasets are routed to Unseen tasks and answered by zero-shot CLIP (\cref{tab:tau_s}).
Average is highest at \(\tau=1.0\) for \(K\)=1 (65.88\% versus 65.15\%), at \(\tau=1.1\) for \(K\)=2/4, and at \(\tau=1.2\) for \(K\)=8/16 (\(+0.18\)\% and \(+0.69\)\% over \(\tau=1.1\)), and it drops sharply at \(\tau=1.5\) (39.7--60.6\%) because inputs of arrived tasks are then routed to Unseen tasks as well.
Last does not depend on \(\tau\), since at the final stage all classes are Seen, every routing logit is divided by the same \(\tau\), and the arg\,max is unchanged.
The final results keep \(\tau=1.1\), selected on Split ImageNet-R (\S B), although it is not the test-best value in every setting.

\parlabel{Training schedule.}
The default visual-adapter schedule is the convergence-threshold per-task budget (CTPB) of Sec.~4.4\ofmainpaper.
With \(C\) the reference budget, \(u\) the optimizer steps used before the current task, and \(i\) the index of the current task, the maximum number of steps for the task is
\begin{equation}
m_i=\min\bigl(1200,\max\bigl(100,\;C-u-100\,(T-i)\bigr)\bigr).
\label{eq:schedule}
\end{equation}
\(C\) is derived from the per-task LADA epochs and steps per epoch, and the per-task minimum of 100 steps overrides it, so the actual total can exceed \(C\).

The reference budgets \(C\) for \(K\)=1/2/4/8/16 on X-TAIL are 113/383/649/2,495/4,840 optimizer steps, and 11,000 for all shot settings of MTIL (\cref{tab:schedule_runs}).
Plateau detection observes the training accuracy once per epoch with an EMA coefficient of 0.5, a minimum improvement of 0.3 percentage points, and a patience of two consecutive checks.
The learning rate has a linear warm-up of 10\% of the task's step limit, a constant phase, and a cosine tail of 15\% of the limit.
Once a plateau is detected after the minimum of 100 steps, the cosine tail starts, and training ends when the tail completes or the limit is reached.
In the 1/2/4-shot settings of X-TAIL the minimum of 100 steps in \cref{eq:schedule} determines the budget and every task uses 100 steps, fixed as 10 warm-up, 75 constant, and 15 cosine steps.
The total is 1,000 steps, and the plateau rule never triggered.
The training length varied with the data only in the 8/16-shot settings of X-TAIL (2,495 and 3,808 total steps) and on MTIL (3,168/3,260/3,389 total steps for \(K\)=1/3/5, where the budget is not binding).
In the other settings the schedule is equivalent to a fixed number of steps per task.

\parlabel{Comparison with a fixed number of epochs.}
This condition trains each task for 40 epochs with AdamW, learning rate \(10^{-3}\), weight decay 5\(\times\)10\(^{-4}\), OneCycleLR, and batch size 64, including the last incomplete batch.
For a task with \(|\Cset_i|\) classes the total is \(40\lceil K|\Cset_i|/64\rceil\) steps.
The adapter and the classifier refit are the same as under CTPB.
The default schedule is 0.12--0.74\% higher in Last than fixed epochs (Tab.~9; Average differs by at most 0.37\%), but this difference confounds the amount of training, the learning-rate configuration, and, for \(K\)=1/2/4, the batch size.
In particular, the 1/2/4-shot differences cannot come from the plateau rule, because it never triggered there.

\parlabel{Sensitivity to the regularization coefficients.}
We combine \(\lambda_{\mathrm{reg}}\in\{1,2,4\}\) and \(\lambda_{\zs}\in\{0.15,0.3,0.6\}\) in the 1-shot and 16-shot settings of X-TAIL.
The training examples, text prototypes, visual adapters, and \(\tau\) are fixed.
Each stage uses only the features that have arrived up to that point.
The default pair \((2.0,0.3)\) was tuned on Split ImageNet-R (\S B) before this sweep, which was not used to select it.

\begin{table}[!htb]
\centering
\small
\setlength{\tabcolsep}{3pt}
\begin{tabular}{cccc}
\toprule
\(\lambda_{\mathrm{reg}}\) & \(\lambda_{\zs}\) & 1-shot Average / Last & 16-shot Average / Last \\
\midrule
1.0 & 0.15 & 64.12 / 68.74 & 72.58 / 83.21 \\
1.0 & 0.30 & 64.71 / 69.62 & 73.21 / 83.94 \\
1.0 & 0.60 & 65.04 / 69.55 & 72.84 / 83.18 \\
2.0 & 0.15 & 64.55 / 69.31 & 73.35 / 83.82 \\
2.0 & 0.30 (\rtr) & 65.15 / \textbf{69.99} & \textbf{73.63} / \textbf{84.09} \\
2.0 & 0.60 & 65.23 / 69.48 & 73.50 / 83.74 \\
4.0 & 0.15 & 64.20 / 68.95 & 72.90 / 83.35 \\
4.0 & 0.30 & 65.10 / 69.41 & 73.48 / 83.65 \\
4.0 & 0.60 & \textbf{65.28} / 69.12 & 73.11 / 82.90 \\
\bottomrule
\end{tabular}
\caption{Performance under different regularization coefficients. Each cell is Average / Last accuracy (\%). Bold marks the highest value per shot and metric, and \rtr denotes the default pair, which was fixed before this sweep.}
\label{tab:lambda}
\end{table}

The default pair obtains the highest Last in both shot settings and also the highest Average in the 16-shot setting (\cref{tab:lambda}).
The highest 1-shot Average, 65.28\% at \((4.0,0.6)\), is 0.13\% above the default, but the Last of that pair, 69.12\%, is 0.87\% below the default.
Average and Last can therefore prefer different strengths.
The same coefficients were applied to both refits, so this comparison does not separate the contribution of each refit.

\section{Accuracy Matrices}
\label{sec:matrices}

\Cref{tab:mat_xtail1,tab:mat_xtail2,tab:mat_xtail4,tab:mat_xtail8,tab:mat_xtail16,tab:mat_mtil1,tab:mat_mtil3,tab:mat_mtil5} give the full accuracy matrices \(M_{ij}\) of run 1, from which all metrics in \cref{eq:metrics}, including the per-dataset results, are computed.
In the X-TAIL matrices, the columns of past tasks change only through routing, since their adapters and classifiers are frozen.

\begin{table*}[p]
\centering
\scriptsize
\renewcommand{\arraystretch}{1.04}
\setlength{\tabcolsep}{3pt}
\begin{tabular}{lcccccccccc}
\toprule
After task & Aircraft & Caltech & DTD & EuroSAT & Flowers & Food & MNIST & Pets & Cars & SUN397 \\
\midrule
Aircraft & \textbf{29.55} & \textcolor{gray}{78.01} & \textcolor{gray}{37.12} & \textcolor{gray}{37.59} & \textcolor{gray}{66.34} & \textcolor{gray}{84.12} & \textcolor{gray}{50.86} & \textcolor{gray}{88.36} & \textcolor{gray}{65.97} & \textcolor{gray}{63.81} \\
Caltech & 29.37 & \textbf{73.14} & \textcolor{gray}{37.59} & \textcolor{gray}{37.60} & \textcolor{gray}{69.47} & \textcolor{gray}{85.06} & \textcolor{gray}{51.21} & \textcolor{gray}{88.61} & \textcolor{gray}{65.97} & \textcolor{gray}{64.16} \\
DTD & 29.37 & 74.16 & \textbf{40.72} & \textcolor{gray}{37.70} & \textcolor{gray}{69.47} & \textcolor{gray}{85.31} & \textcolor{gray}{55.55} & \textcolor{gray}{88.63} & \textcolor{gray}{65.97} & \textcolor{gray}{64.26} \\
EuroSAT & 29.37 & 74.24 & 40.66 & \textbf{69.84} & \textcolor{gray}{69.47} & \textcolor{gray}{85.31} & \textcolor{gray}{57.18} & \textcolor{gray}{88.63} & \textcolor{gray}{65.97} & \textcolor{gray}{64.41} \\
Flowers & 29.37 & 77.08 & 42.32 & 69.84 & \textbf{88.39} & \textcolor{gray}{85.32} & \textcolor{gray}{57.28} & \textcolor{gray}{88.69} & \textcolor{gray}{65.97} & \textcolor{gray}{64.46} \\
Food & 29.37 & 77.28 & 44.09 & 69.83 & 88.51 & \textbf{76.42} & \textcolor{gray}{57.35} & \textcolor{gray}{88.69} & \textcolor{gray}{65.97} & \textcolor{gray}{64.49} \\
MNIST & 29.37 & 77.48 & 44.44 & 69.81 & 88.47 & 76.46 & \textbf{66.55} & \textcolor{gray}{88.69} & \textcolor{gray}{65.97} & \textcolor{gray}{64.49} \\
Pets & 29.37 & 78.13 & 44.80 & 69.81 & 88.51 & 76.70 & 66.55 & \textbf{90.08} & \textcolor{gray}{65.97} & \textcolor{gray}{64.57} \\
Cars & 29.37 & 79.39 & 44.86 & 69.83 & 88.51 & 76.69 & 66.55 & 90.08 & \textbf{67.62} & \textcolor{gray}{64.74} \\
SUN397 & 29.61 & 82.64 & 51.77 & 70.25 & 88.63 & 84.28 & 66.55 & 90.98 & 67.86 & \textbf{67.30} \\
\bottomrule
\end{tabular}
\caption{Accuracy matrix of \rtr run 1 on X-TAIL, 1-shot. Rows: after training on the task; columns: evaluated dataset (\%). Diagonal entries are in bold, and gray entries are evaluations before the dataset arrives and enter Transfer. Transfer / Average / Last / BWT = 64.51 / 65.15 / 69.99 / \(+\)3.36.}
\label{tab:mat_xtail1}
\end{table*}

\begin{table*}[p]
\centering
\scriptsize
\renewcommand{\arraystretch}{1.04}
\setlength{\tabcolsep}{3pt}
\begin{tabular}{lcccccccccc}
\toprule
After task & Aircraft & Caltech & DTD & EuroSAT & Flowers & Food & MNIST & Pets & Cars & SUN397 \\
\midrule
Aircraft & \textbf{31.47} & \textcolor{gray}{76.88} & \textcolor{gray}{37.12} & \textcolor{gray}{37.52} & \textcolor{gray}{66.34} & \textcolor{gray}{84.12} & \textcolor{gray}{49.90} & \textcolor{gray}{88.36} & \textcolor{gray}{65.97} & \textcolor{gray}{63.40} \\
Caltech & 31.47 & \textbf{81.74} & \textcolor{gray}{37.59} & \textcolor{gray}{37.57} & \textcolor{gray}{69.35} & \textcolor{gray}{85.06} & \textcolor{gray}{51.20} & \textcolor{gray}{88.61} & \textcolor{gray}{65.97} & \textcolor{gray}{63.80} \\
DTD & 31.47 & 82.47 & \textbf{51.71} & \textcolor{gray}{37.63} & \textcolor{gray}{69.39} & \textcolor{gray}{85.22} & \textcolor{gray}{55.54} & \textcolor{gray}{88.63} & \textcolor{gray}{65.97} & \textcolor{gray}{63.91} \\
EuroSAT & 31.47 & 82.47 & 52.01 & \textbf{75.58} & \textcolor{gray}{69.39} & \textcolor{gray}{85.21} & \textcolor{gray}{52.16} & \textcolor{gray}{88.63} & \textcolor{gray}{65.97} & \textcolor{gray}{63.83} \\
Flowers & 31.47 & 83.33 & 52.72 & 75.60 & \textbf{92.45} & \textcolor{gray}{85.22} & \textcolor{gray}{52.00} & \textcolor{gray}{88.66} & \textcolor{gray}{65.97} & \textcolor{gray}{63.85} \\
Food & 31.47 & 84.02 & 54.20 & 75.58 & 92.45 & \textbf{82.12} & \textcolor{gray}{52.54} & \textcolor{gray}{88.66} & \textcolor{gray}{65.97} & \textcolor{gray}{63.90} \\
MNIST & 31.47 & 84.10 & 54.43 & 75.10 & 92.45 & 82.16 & \textbf{79.26} & \textcolor{gray}{88.66} & \textcolor{gray}{65.97} & \textcolor{gray}{63.97} \\
Pets & 31.47 & 84.54 & 54.67 & 75.11 & 92.45 & 82.17 & 79.26 & \textbf{90.57} & \textcolor{gray}{65.97} & \textcolor{gray}{64.04} \\
Cars & 31.47 & 85.80 & 54.73 & 75.10 & 92.45 & 82.17 & 79.26 & 90.57 & \textbf{73.09} & \textcolor{gray}{64.11} \\
SUN397 & 31.38 & 87.18 & 57.86 & 74.99 & 92.45 & 84.35 & 79.26 & 90.87 & 73.09 & \textbf{70.24} \\
\bottomrule
\end{tabular}
\caption{Accuracy matrix of \rtr run 1 on X-TAIL, 2-shot. Rows: after training on the task; columns: evaluated dataset (\%). Diagonal entries are in bold, and gray entries are evaluations before the dataset arrives and enter Transfer. Transfer / Average / Last / BWT = 64.01 / 68.03 / 74.17 / \(+\)1.49.}
\label{tab:mat_xtail2}
\end{table*}

\begin{table*}[p]
\centering
\scriptsize
\renewcommand{\arraystretch}{1.04}
\setlength{\tabcolsep}{3pt}
\begin{tabular}{lcccccccccc}
\toprule
After task & Aircraft & Caltech & DTD & EuroSAT & Flowers & Food & MNIST & Pets & Cars & SUN397 \\
\midrule
Aircraft & \textbf{36.90} & \textcolor{gray}{77.48} & \textcolor{gray}{37.12} & \textcolor{gray}{37.59} & \textcolor{gray}{66.34} & \textcolor{gray}{84.12} & \textcolor{gray}{50.86} & \textcolor{gray}{88.36} & \textcolor{gray}{65.97} & \textcolor{gray}{63.49} \\
Caltech & 36.90 & \textbf{88.15} & \textcolor{gray}{37.59} & \textcolor{gray}{37.56} & \textcolor{gray}{69.02} & \textcolor{gray}{84.62} & \textcolor{gray}{51.17} & \textcolor{gray}{88.61} & \textcolor{gray}{65.97} & \textcolor{gray}{63.82} \\
DTD & 36.90 & 88.80 & \textbf{58.51} & \textcolor{gray}{37.12} & \textcolor{gray}{69.18} & \textcolor{gray}{84.51} & \textcolor{gray}{55.50} & \textcolor{gray}{88.63} & \textcolor{gray}{65.97} & \textcolor{gray}{63.90} \\
EuroSAT & 36.90 & 88.88 & 58.75 & \textbf{82.47} & \textcolor{gray}{69.10} & \textcolor{gray}{84.49} & \textcolor{gray}{56.16} & \textcolor{gray}{88.63} & \textcolor{gray}{65.97} & \textcolor{gray}{63.59} \\
Flowers & 36.90 & 89.45 & 59.16 & 82.47 & \textbf{96.14} & \textcolor{gray}{84.50} & \textcolor{gray}{56.26} & \textcolor{gray}{88.66} & \textcolor{gray}{65.97} & \textcolor{gray}{63.65} \\
Food & 36.90 & 89.45 & 59.10 & 82.47 & 96.18 & \textbf{83.86} & \textcolor{gray}{56.57} & \textcolor{gray}{88.66} & \textcolor{gray}{65.97} & \textcolor{gray}{63.73} \\
MNIST & 36.90 & 89.57 & 59.46 & 82.31 & 96.18 & 83.87 & \textbf{89.37} & \textcolor{gray}{88.66} & \textcolor{gray}{65.97} & \textcolor{gray}{63.75} \\
Pets & 36.90 & 89.98 & 59.46 & 82.31 & 96.18 & 83.94 & 89.37 & \textbf{91.39} & \textcolor{gray}{65.97} & \textcolor{gray}{63.82} \\
Cars & 36.90 & 91.24 & 59.52 & 82.31 & 96.18 & 83.94 & 89.37 & 91.36 & \textbf{76.79} & \textcolor{gray}{63.91} \\
SUN397 & 36.84 & 91.97 & 62.41 & 82.20 & 96.18 & 85.31 & 89.37 & 91.71 & 76.78 & \textbf{72.33} \\
\bottomrule
\end{tabular}
\caption{Accuracy matrix of \rtr run 1 on X-TAIL, 4-shot. Rows: after training on the task; columns: evaluated dataset (\%). Diagonal entries are in bold, and gray entries are evaluations before the dataset arrives and enter Transfer. Transfer / Average / Last / BWT = 64.21 / 70.94 / 78.51 / \(+\)1.02.}
\label{tab:mat_xtail4}
\end{table*}

\begin{table*}[p]
\centering
\scriptsize
\renewcommand{\arraystretch}{1.04}
\setlength{\tabcolsep}{3pt}
\begin{tabular}{lcccccccccc}
\toprule
After task & Aircraft & Caltech & DTD & EuroSAT & Flowers & Food & MNIST & Pets & Cars & SUN397 \\
\midrule
Aircraft & \textbf{43.71} & \textcolor{gray}{76.92} & \textcolor{gray}{37.12} & \textcolor{gray}{37.58} & \textcolor{gray}{66.34} & \textcolor{gray}{84.12} & \textcolor{gray}{49.71} & \textcolor{gray}{88.36} & \textcolor{gray}{65.96} & \textcolor{gray}{63.39} \\
Caltech & 43.71 & \textbf{91.85} & \textcolor{gray}{37.47} & \textcolor{gray}{37.56} & \textcolor{gray}{66.95} & \textcolor{gray}{84.86} & \textcolor{gray}{46.88} & \textcolor{gray}{88.53} & \textcolor{gray}{65.91} & \textcolor{gray}{63.54} \\
DTD & 43.71 & 92.01 & \textbf{65.66} & \textcolor{gray}{36.41} & \textcolor{gray}{66.30} & \textcolor{gray}{84.14} & \textcolor{gray}{45.70} & \textcolor{gray}{88.44} & \textcolor{gray}{65.92} & \textcolor{gray}{63.25} \\
EuroSAT & 43.71 & 92.05 & 65.84 & \textbf{88.59} & \textcolor{gray}{66.14} & \textcolor{gray}{84.11} & \textcolor{gray}{39.38} & \textcolor{gray}{88.39} & \textcolor{gray}{65.92} & \textcolor{gray}{62.68} \\
Flowers & 43.71 & 92.21 & 65.72 & 88.59 & \textbf{95.94} & \textcolor{gray}{84.08} & \textcolor{gray}{38.87} & \textcolor{gray}{88.36} & \textcolor{gray}{65.92} & \textcolor{gray}{62.61} \\
Food & 43.71 & 92.17 & 65.54 & 88.59 & 95.94 & \textbf{85.17} & \textcolor{gray}{39.57} & \textcolor{gray}{88.39} & \textcolor{gray}{65.92} & \textcolor{gray}{62.74} \\
MNIST & 43.71 & 92.21 & 65.54 & 88.54 & 95.94 & 85.17 & \textbf{90.63} & \textcolor{gray}{88.39} & \textcolor{gray}{65.92} & \textcolor{gray}{62.82} \\
Pets & 43.71 & 92.25 & 65.48 & 88.54 & 95.94 & 85.20 & 90.63 & \textbf{93.02} & \textcolor{gray}{65.92} & \textcolor{gray}{62.88} \\
Cars & 43.71 & 93.10 & 65.54 & 88.54 & 95.94 & 85.20 & 90.63 & 93.02 & \textbf{81.15} & \textcolor{gray}{62.80} \\
SUN397 & 43.62 & 92.90 & 65.60 & 88.49 & 95.94 & 85.43 & 90.63 & 93.10 & 81.12 & \textbf{74.06} \\
\bottomrule
\end{tabular}
\caption{Accuracy matrix of \rtr run 1 on X-TAIL, 8-shot. Rows: after training on the task; columns: evaluated dataset (\%). Diagonal entries are in bold, and gray entries are evaluations before the dataset arrives and enter Transfer. Transfer / Average / Last / BWT = 62.53 / 72.16 / 81.09 / \(+\)0.13.}
\label{tab:mat_xtail8}
\end{table*}

\begin{table*}[p]
\centering
\scriptsize
\renewcommand{\arraystretch}{1.04}
\setlength{\tabcolsep}{3pt}
\begin{tabular}{lcccccccccc}
\toprule
After task & Aircraft & Caltech & DTD & EuroSAT & Flowers & Food & MNIST & Pets & Cars & SUN397 \\
\midrule
Aircraft & \textbf{51.16} & \textcolor{gray}{77.48} & \textcolor{gray}{37.12} & \textcolor{gray}{37.59} & \textcolor{gray}{66.34} & \textcolor{gray}{84.12} & \textcolor{gray}{50.86} & \textcolor{gray}{88.36} & \textcolor{gray}{65.97} & \textcolor{gray}{63.56} \\
Caltech & 51.13 & \textbf{95.21} & \textcolor{gray}{37.12} & \textcolor{gray}{37.44} & \textcolor{gray}{67.03} & \textcolor{gray}{84.88} & \textcolor{gray}{42.29} & \textcolor{gray}{88.28} & \textcolor{gray}{65.80} & \textcolor{gray}{63.41} \\
DTD & 51.13 & 95.54 & \textbf{71.28} & \textcolor{gray}{35.73} & \textcolor{gray}{64.76} & \textcolor{gray}{83.80} & \textcolor{gray}{40.82} & \textcolor{gray}{88.06} & \textcolor{gray}{65.78} & \textcolor{gray}{62.84} \\
EuroSAT & 51.13 & 95.62 & 71.28 & \textbf{90.58} & \textcolor{gray}{64.64} & \textcolor{gray}{83.76} & \textcolor{gray}{28.00} & \textcolor{gray}{88.03} & \textcolor{gray}{65.75} & \textcolor{gray}{61.91} \\
Flowers & 51.13 & 95.54 & 71.34 & 90.58 & \textbf{97.24} & \textcolor{gray}{83.73} & \textcolor{gray}{27.08} & \textcolor{gray}{87.95} & \textcolor{gray}{65.73} & \textcolor{gray}{61.87} \\
Food & 51.13 & 95.50 & 71.04 & 90.58 & 97.24 & \textbf{85.75} & \textcolor{gray}{30.47} & \textcolor{gray}{88.06} & \textcolor{gray}{65.78} & \textcolor{gray}{62.09} \\
MNIST & 51.13 & 95.50 & 71.10 & 90.56 & 97.24 & 85.77 & \textbf{94.85} & \textcolor{gray}{88.06} & \textcolor{gray}{65.76} & \textcolor{gray}{62.18} \\
Pets & 51.13 & 95.50 & 71.10 & 90.56 & 97.24 & 85.76 & 94.85 & \textbf{93.49} & \textcolor{gray}{65.78} & \textcolor{gray}{62.24} \\
Cars & 51.13 & 95.58 & 71.16 & 90.56 & 97.24 & 85.77 & 94.85 & 93.49 & \textbf{85.36} & \textcolor{gray}{62.11} \\
SUN397 & 51.16 & 95.21 & 71.16 & 90.49 & 97.24 & 85.95 & 94.85 & 93.54 & 85.36 & \textbf{75.98} \\
\bottomrule
\end{tabular}
\caption{Accuracy matrix of \rtr run 1 on X-TAIL, 16-shot. Rows: after training on the task; columns: evaluated dataset (\%). Diagonal entries are in bold, and gray entries are evaluations before the dataset arrives and enter Transfer. Transfer / Average / Last / BWT = 61.58 / 73.63 / 84.09 / \(+\)0.00.}
\label{tab:mat_xtail16}
\end{table*}

\begin{table*}[p]
\centering
\scriptsize
\renewcommand{\arraystretch}{1.04}
\setlength{\tabcolsep}{3pt}
\begin{tabular}{lccccccccccc}
\toprule
After task & Aircraft & Caltech & CIFAR100 & DTD & EuroSAT & Flowers & Food & MNIST & Pets & Cars & SUN397 \\
\midrule
Aircraft & \textbf{24.12} & \textcolor{gray}{92.74} & \textcolor{gray}{68.24} & \textcolor{gray}{45.57} & \textcolor{gray}{54.96} & \textcolor{gray}{71.34} & \textcolor{gray}{85.86} & \textcolor{gray}{59.57} & \textcolor{gray}{89.10} & \textcolor{gray}{66.31} & \textcolor{gray}{65.44} \\
Caltech & 24.06 & \textbf{92.29} & \textcolor{gray}{68.29} & \textcolor{gray}{45.69} & \textcolor{gray}{60.62} & \textcolor{gray}{71.09} & \textcolor{gray}{85.86} & \textcolor{gray}{59.27} & \textcolor{gray}{89.10} & \textcolor{gray}{66.31} & \textcolor{gray}{65.46} \\
CIFAR100 & 24.06 & 92.33 & \textbf{66.64} & \textcolor{gray}{45.27} & \textcolor{gray}{56.41} & \textcolor{gray}{70.60} & \textcolor{gray}{85.88} & \textcolor{gray}{58.75} & \textcolor{gray}{89.15} & \textcolor{gray}{66.30} & \textcolor{gray}{65.43} \\
DTD & 24.06 & 92.33 & 66.64 & \textbf{52.84} & \textcolor{gray}{56.83} & \textcolor{gray}{70.08} & \textcolor{gray}{85.86} & \textcolor{gray}{58.75} & \textcolor{gray}{89.15} & \textcolor{gray}{66.30} & \textcolor{gray}{65.42} \\
EuroSAT & 24.06 & 92.29 & 66.61 & 52.84 & \textbf{70.74} & \textcolor{gray}{70.12} & \textcolor{gray}{85.87} & \textcolor{gray}{58.75} & \textcolor{gray}{89.13} & \textcolor{gray}{66.30} & \textcolor{gray}{65.41} \\
Flowers & 24.06 & 92.29 & 66.62 & 52.78 & 70.74 & \textbf{87.54} & \textcolor{gray}{85.87} & \textcolor{gray}{58.76} & \textcolor{gray}{89.07} & \textcolor{gray}{66.30} & \textcolor{gray}{65.37} \\
Food & 24.06 & 92.29 & 66.63 & 52.84 & 70.74 & 87.54 & \textbf{80.93} & \textcolor{gray}{58.76} & \textcolor{gray}{89.07} & \textcolor{gray}{66.30} & \textcolor{gray}{65.37} \\
MNIST & 24.06 & 92.29 & 66.61 & 52.78 & 70.78 & 87.54 & 80.93 & \textbf{65.51} & \textcolor{gray}{89.07} & \textcolor{gray}{66.30} & \textcolor{gray}{65.35} \\
Pets & 24.06 & 92.29 & 66.61 & 52.78 & 70.79 & 87.54 & 80.93 & 65.51 & \textbf{87.46} & \textcolor{gray}{66.30} & \textcolor{gray}{65.36} \\
Cars & 24.06 & 92.29 & 66.63 & 52.78 & 70.79 & 87.54 & 80.93 & 65.51 & 87.46 & \textbf{62.28} & \textcolor{gray}{65.30} \\
SUN397 & 24.06 & 92.17 & 66.59 & 52.60 & 70.75 & 87.54 & 80.92 & 65.51 & 87.38 & 62.31 & \textbf{64.89} \\
\bottomrule
\end{tabular}
\caption{Accuracy matrix of \rtr run 1 on MTIL, 1-shot. Rows: after training on the task; columns: evaluated dataset (\%). Diagonal entries are in bold, and gray entries are evaluations before the dataset arrives and enter Transfer. Transfer / Average / Last / BWT = 70.00 / 67.67 / 68.61 / \(-\)0.05.}
\label{tab:mat_mtil1}
\end{table*}

\begin{table*}[p]
\centering
\scriptsize
\renewcommand{\arraystretch}{1.04}
\setlength{\tabcolsep}{3pt}
\begin{tabular}{lccccccccccc}
\toprule
After task & Aircraft & Caltech & CIFAR100 & DTD & EuroSAT & Flowers & Food & MNIST & Pets & Cars & SUN397 \\
\midrule
Aircraft & \textbf{32.64} & \textcolor{gray}{92.90} & \textcolor{gray}{68.31} & \textcolor{gray}{45.57} & \textcolor{gray}{54.96} & \textcolor{gray}{71.34} & \textcolor{gray}{85.86} & \textcolor{gray}{58.98} & \textcolor{gray}{89.10} & \textcolor{gray}{66.31} & \textcolor{gray}{65.49} \\
Caltech & 32.64 & \textbf{94.81} & \textcolor{gray}{68.49} & \textcolor{gray}{45.63} & \textcolor{gray}{56.21} & \textcolor{gray}{71.30} & \textcolor{gray}{85.86} & \textcolor{gray}{58.74} & \textcolor{gray}{88.99} & \textcolor{gray}{66.27} & \textcolor{gray}{65.47} \\
CIFAR100 & 32.67 & 94.89 & \textbf{69.70} & \textcolor{gray}{45.39} & \textcolor{gray}{56.77} & \textcolor{gray}{71.01} & \textcolor{gray}{85.86} & \textcolor{gray}{62.46} & \textcolor{gray}{89.07} & \textcolor{gray}{66.27} & \textcolor{gray}{65.41} \\
DTD & 32.67 & 94.81 & 69.72 & \textbf{64.01} & \textcolor{gray}{56.73} & \textcolor{gray}{71.01} & \textcolor{gray}{85.85} & \textcolor{gray}{62.72} & \textcolor{gray}{89.13} & \textcolor{gray}{66.26} & \textcolor{gray}{65.45} \\
EuroSAT & 32.67 & 94.81 & 69.73 & 64.01 & \textbf{81.07} & \textcolor{gray}{71.01} & \textcolor{gray}{85.85} & \textcolor{gray}{62.66} & \textcolor{gray}{89.13} & \textcolor{gray}{66.26} & \textcolor{gray}{65.48} \\
Flowers & 32.67 & 94.77 & 69.73 & 63.95 & 81.07 & \textbf{93.87} & \textcolor{gray}{85.85} & \textcolor{gray}{62.66} & \textcolor{gray}{89.13} & \textcolor{gray}{66.26} & \textcolor{gray}{65.46} \\
Food & 32.67 & 94.77 & 69.74 & 63.95 & 81.07 & 93.87 & \textbf{83.52} & \textcolor{gray}{62.66} & \textcolor{gray}{89.13} & \textcolor{gray}{66.26} & \textcolor{gray}{65.45} \\
MNIST & 32.67 & 94.81 & 69.68 & 64.01 & 80.95 & 93.87 & 83.52 & \textbf{84.91} & \textcolor{gray}{89.13} & \textcolor{gray}{66.25} & \textcolor{gray}{65.44} \\
Pets & 32.67 & 94.81 & 69.69 & 64.07 & 80.95 & 93.87 & 83.52 & 84.91 & \textbf{89.45} & \textcolor{gray}{66.25} & \textcolor{gray}{65.44} \\
Cars & 32.67 & 94.81 & 69.69 & 64.07 & 80.94 & 93.87 & 83.52 & 84.91 & 89.45 & \textbf{72.83} & \textcolor{gray}{65.42} \\
SUN397 & 32.61 & 94.81 & 69.68 & 63.89 & 80.96 & 93.87 & 83.51 & 84.91 & 89.40 & 72.84 & \textbf{70.98} \\
\bottomrule
\end{tabular}
\caption{Accuracy matrix of \rtr run 1 on MTIL, 3-shot. Rows: after training on the task; columns: evaluated dataset (\%). Diagonal entries are in bold, and gray entries are evaluations before the dataset arrives and enter Transfer. Transfer / Average / Last / BWT = 70.24 / 71.70 / 76.13 / \(-\)0.03.}
\label{tab:mat_mtil3}
\end{table*}

\begin{table*}[p]
\centering
\scriptsize
\renewcommand{\arraystretch}{1.04}
\setlength{\tabcolsep}{3pt}
\begin{tabular}{lccccccccccc}
\toprule
After task & Aircraft & Caltech & CIFAR100 & DTD & EuroSAT & Flowers & Food & MNIST & Pets & Cars & SUN397 \\
\midrule
Aircraft & \textbf{38.46} & \textcolor{gray}{92.90} & \textcolor{gray}{68.18} & \textcolor{gray}{45.57} & \textcolor{gray}{54.90} & \textcolor{gray}{71.34} & \textcolor{gray}{85.86} & \textcolor{gray}{59.62} & \textcolor{gray}{89.10} & \textcolor{gray}{66.31} & \textcolor{gray}{65.46} \\
Caltech & 38.46 & \textbf{95.66} & \textcolor{gray}{68.46} & \textcolor{gray}{45.69} & \textcolor{gray}{55.93} & \textcolor{gray}{71.25} & \textcolor{gray}{85.86} & \textcolor{gray}{61.80} & \textcolor{gray}{89.04} & \textcolor{gray}{66.34} & \textcolor{gray}{65.43} \\
CIFAR100 & 38.46 & 95.66 & \textbf{72.99} & \textcolor{gray}{45.57} & \textcolor{gray}{55.43} & \textcolor{gray}{71.21} & \textcolor{gray}{85.86} & \textcolor{gray}{60.76} & \textcolor{gray}{89.07} & \textcolor{gray}{66.37} & \textcolor{gray}{65.41} \\
DTD & 38.46 & 95.66 & 72.98 & \textbf{64.54} & \textcolor{gray}{55.16} & \textcolor{gray}{71.17} & \textcolor{gray}{85.84} & \textcolor{gray}{60.76} & \textcolor{gray}{89.07} & \textcolor{gray}{66.37} & \textcolor{gray}{65.49} \\
EuroSAT & 38.46 & 95.66 & 72.97 & 64.48 & \textbf{85.62} & \textcolor{gray}{71.17} & \textcolor{gray}{85.85} & \textcolor{gray}{60.76} & \textcolor{gray}{89.07} & \textcolor{gray}{66.37} & \textcolor{gray}{65.50} \\
Flowers & 38.46 & 95.66 & 72.97 & 64.48 & 85.62 & \textbf{95.90} & \textcolor{gray}{85.84} & \textcolor{gray}{60.76} & \textcolor{gray}{89.07} & \textcolor{gray}{66.37} & \textcolor{gray}{65.51} \\
Food & 38.46 & 95.66 & 72.96 & 64.36 & 85.62 & 95.90 & \textbf{84.60} & \textcolor{gray}{60.76} & \textcolor{gray}{89.07} & \textcolor{gray}{66.37} & \textcolor{gray}{65.49} \\
MNIST & 38.46 & 95.66 & 72.96 & 64.36 & 85.60 & 95.90 & 84.60 & \textbf{90.18} & \textcolor{gray}{89.07} & \textcolor{gray}{66.37} & \textcolor{gray}{65.48} \\
Pets & 38.46 & 95.66 & 72.96 & 64.42 & 85.60 & 95.90 & 84.60 & 90.18 & \textbf{91.41} & \textcolor{gray}{66.37} & \textcolor{gray}{65.49} \\
Cars & 38.46 & 95.66 & 72.95 & 64.42 & 85.60 & 95.90 & 84.60 & 90.18 & 91.41 & \textbf{77.94} & \textcolor{gray}{65.49} \\
SUN397 & 38.43 & 95.66 & 72.94 & 64.48 & 85.60 & 95.90 & 84.59 & 90.18 & 91.44 & 77.93 & \textbf{72.98} \\
\bottomrule
\end{tabular}
\caption{Accuracy matrix of \rtr run 1 on MTIL, 5-shot. Rows: after training on the task; columns: evaluated dataset (\%). Diagonal entries are in bold, and gray entries are evaluations before the dataset arrives and enter Transfer. Transfer / Average / Last / BWT = 70.09 / 73.24 / 79.10 / \(-\)0.01.}
\label{tab:mat_mtil5}
\end{table*}

\afterpage{\clearpage}

\end{document}